\documentclass[10pt,twocolumn,letterpaper]{article}

\usepackage[pagenumbers]{cvpr} 

\definecolor{cvprblue}{rgb}{0.21,0.49,0.74}
\usepackage[pagebackref,breaklinks,colorlinks,allcolors=cvprblue]{hyperref}

\usepackage{booktabs}
\usepackage{multirow}
\usepackage{pifont}
\usepackage[table]{xcolor}
\usepackage{graphicx}
\usepackage{selectp}
\newcommand{\xmark}{\ding{55}}

\def\confName{CVPR}
\def\confYear{2027}

\title{Semantic Segmentation Through Aligned Generation}

\author{
Francisco Caetano$^{1,*}$, 
Christiaan Viviers$^{1,*}$,  
Fons van der Sommen$^{1}$ \\
$^{1}$ARIA Lab, Eindhoven University of Technology \\
$^{*}$Equal contribution
}

\begin{document}
\maketitle
\begin{abstract}
Unified models promise to combine visual perception and synthesis within a single network, yet their understanding often lags behind specialized models. 
We investigate this gap through semantic segmentation and semantic image synthesis, two complementary mappings between images and semantic layouts.
We identify two key limitations of existing flow-based approaches: generative representations lack the spatially resolved semantics needed for dense prediction, and autoencoders trained on natural images struggle to decode segmentation masks.
To address these limitations, we introduce 2Symm2Flow, a bidirectional model built on a pretrained flow transformer. 
Image and mask tokens share spatial coordinates and are aligned with features from a frozen vision foundation model. A lightweight segmentation decoder, jointly optimized with the transformer, enables one-step segmentation while preserving multi-step image synthesis.
On CelebAMask-HQ, 2Symm2Flow achieves state-of-the-art semantic image synthesis~(FID 4.9) and competitive segmentation performance~(80.5 mIoU), substantially outperforming previous models. When extended to a larger unified multimodal model, these core principles achieve state-of-the-art results, reaching an FID of 5.3 and 49.2 mIoU on COCO-Stuff. These results demonstrate that representation alignment can close the gap between visual understanding and generation without compromising synthesis quality. The project page is available at \href{https://caetas.github.io/2symm2flow.html}{caetas.github.io/2symm2flow.html}.
\end{abstract}
    
\section{Introduction}
\label{sec:intro}

A long-standing goal in computer vision is to develop a single model that can both \emph{understand} and \emph{generate} visual content. This goal has recently materialized as \emph{unified multimodal models}~(UMMs)~\cite{team2024chameleon,zhou2025transfusion,xie2025showo,wu2025janus,deng2025bagel}, which couple visual understanding and image generation within one backbone through autoregressive next-token prediction, diffusion, or a hybrid of both~\cite{zhang2025unified}. Beyond parameter sharing, the appeal of UMMs lies in the prospect of \emph{synergy}, i.e., the idea that generation could benefit from semantic visual understanding and that understanding should profit from the fine-grained expertise required for generation. In practice, this synergy is far from guaranteed, and several works decouple the visual representations used for each task~\cite{wu2025janus,chen2025janus}, exposing a gap between the abstract features needed to understand an image and the pixel-faithful features needed to generate one. More recently, this paradigm has been pushed towards classical perception, casting detection, segmentation, and depth estimation as instruction-driven generation, with dense targets produced as images~\cite{han2026vision,bananavision}.

\begin{figure}[t]
  \centering
  \includegraphics[width=\columnwidth]{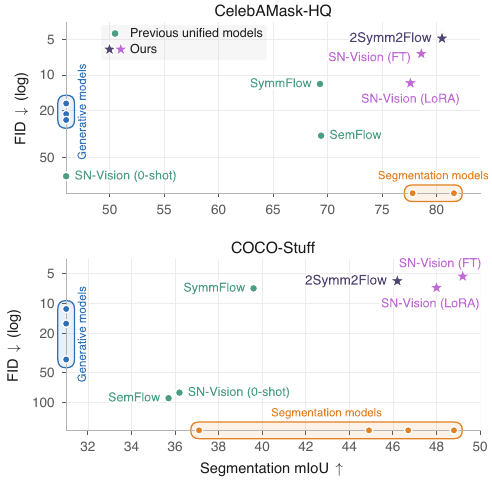}
  \caption{Segmentation and synthesis performance on CelebAMask-HQ and COCO-Stuff. 2Symm2Flow core principles improves both tasks over previous unified models.}
  \label{fig:plot_summary}
\end{figure}

Semantic segmentation and semantic image synthesis can be viewed as two directions of the same problem; the former maps an image to its dense semantic layout, while the latter maps a layout to a plausible image.
Both are governed by the same joint distribution over images and label maps, yet they have largely been studied in isolation, through discriminative segmenters~\cite{cheng2021per,cheng2022masked,xie2021segformer} and conditional generative models~\cite{park2019semantic,wang2022semantic,zhang2023adding,ko2024stochastic}. Diffusion models have been repurposed for dense perception~\cite{baranchuk2022label,zhao2023unleashing,ke2024repurposing}, showing that generative priors encode rich semantic structure; however, these approaches dedicate a separate model to each direction. Language-centric UMMs, in turn, treat each task as a separate instruction-conditioned generation problem and do not exploit the fact that segmentation and synthesis are inverse transports between joint distributions.

Flow matching~\cite{lipman2023flow,liu2023flow,albergo2023building} offers a natural way to bind both directions in a single model, learning a transport between two arbitrary distributions rather than from Gaussian noise alone. This has been leveraged by learning a rectified flow between image and mask latents, so segmentation and synthesis integrate the same ODE forwards and backwards~\cite{wang2024semflow}. However, a direct transport between the two modalities is ill-suited to the one-to-many nature of synthesis, where a single layout admits many valid images, and diversity must be recovered by perturbing the masks. Symmetrical Flow Matching~(SymmFlow)~\cite{Caetano_2026} resolves this by jointly modeling the forward and reverse transformations under a symmetric objective in which each modality is paired with its own noise, preserving sufficient entropy for diverse synthesis and extending to image-level labels~\cite{caetano2025medsymmflow}.

Yet, as with UMMs, these models still underperform in understanding: segmentation trails specialized segmenters and requires the same multi-step pipeline as generation. We argue that this gap is not an inherent cost of sharing one network, but stems from two misalignments. The first lies in the representation. Features learned through velocity regression favor transport over semantic separation and only weakly align with self-supervised encoders such as DINOv2~\cite{oquab2023dinov2}. Closing this gap, particularly in its spatial structure, improves generation~\cite{yu2025repa,singh2025irepa}, and we argue that it matters even more for understanding. The second lies in the readout. Masks are encoded and decoded by an autoencoder trained on natural images, which struggles with the piecewise-constant structure of segmentation maps, especially at their boundaries. Once the readout is aligned, segmentation no longer needs the multi-step pipeline of generation: its ambiguity stems from genuine uncertainty, mostly at object boundaries and in the label hierarchy, and does not emerge from progressively destroying the image, so all the evidence is available at the start of the trajectory, and a single step suffices~\cite{garcia2025fine,he2025lotus}.


In this work, we introduce \textbf{2Symm2Flow}, a unified flow model for semantic segmentation and semantic image synthesis that corrects both misalignments within a pretrained flow transformer. We make the following contributions.
(a)~An analysis that traces the understanding gap of unified models to the representation and mask readout misalignments.
(b)~2Symm2Flow, which scales SymmFlow to a pretrained flow transformer, aligns image and mask tokens with foundation-model image features and reads out masks with a jointly trained segmentation decoder, enabling one-step segmentation alongside multi-step synthesis.
(c)~Experiments on CelebAMask-HQ and COCO-Stuff showing state-of-the-art semantic image synthesis and segmentation, well ahead of previous unified flow models.
(d)~A transfer of these principles to SenseNova-Vision, a 14B-parameter UMM, elevating it to the level of the strongest dedicated segmenter on COCO-Stuff and demonstrating that the principles do not depend on the symmetric formulation.
\section{Related Work}
\label{sec:related}

An extended discussion is provided in \cref{sec:supp_related}. 

\subsection{Semantic segmentation}

Semantic segmentation assigns a semantic label to each pixel of an image.
Conventional approaches combine a strong backbone with a task-specific decoder head~\cite{cheng2021per,cheng2022masked,xie2021segformer}, with specialized designs for domains such as face parsing~\cite{zheng2022decoupled,narayan2025segface}.
Diffusion models have since been explored for segmentation, either by generating masks through iterative denoising~\cite{amit2021segdiff,gu2024diffusioninst,wang2024explore} or by using pretrained generators as feature extractors~\cite{baranchuk2022label,zhao2023unleashing}.
Diffusion-based dense prediction further showed that a single deterministic step can be both faster and more accurate than multi-step sampling~\cite{garcia2025fine,he2025lotus}.
SemFlow~\cite{wang2024semflow} argues that the stochastic nature of diffusion conflicts with the deterministic requirements of segmentation and replaces it with a rectified flow that transports images directly to masks.
SymmFlow~\cite{Caetano_2026} instead embraces the probabilistic nature of segmentation, accounting for inter-observer variability by pairing the mask with its own noise.
2Symm2Flow retains this formulation but attributes such variability to uncertainty at object boundaries and in the label hierarchy and therefore reads out the segmentation in a single function evaluation.

\subsection{Semantic image synthesis}

Semantic image synthesis generates realistic images from semantic layouts~\cite{li2019diverse,liu2019learning,lv2022semantic}.
GAN-based models inject the layout into the generator~\cite{isola2017image,wang2018high,park2019semantic,wang2021image}, but often suffer from mode collapse.
Diffusion models instead treat the mask as a control signal~\cite{wang2022semantic,ko2024stochastic,gao2024scp}, possibly on top of large pretrained text-to-image models~\cite{zhang2023adding}, while bridge-based models learn a direct transport between both domains~\cite{li2023bbdm}.
All of these approaches rely on unidirectional generators, which precludes a unified treatment of segmentation and synthesis within a single model.

\begin{figure*}[t]
  \centering
  \includegraphics[width=\textwidth]{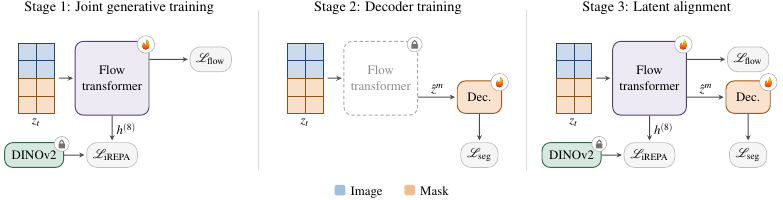}
  \caption{Training stages of 2Symm2Flow. Stage~1 trains the flow transformer on the noisy image--mask sequence $z_t$. Stage~2 freezes it and aligns the segmentation decoder with the one-step projection mask predictions $\hat z^{m}$, and Stage~3 fine-tunes both jointly.}
  \label{fig:overview}
\end{figure*}

\subsection{Representation alignment}

Representation alignment has emerged as an effective way to accelerate the training of diffusion and flow-matching transformers.
REPA~\cite{yu2025repa} aligns the noisy hidden states of the denoiser with clean-image features of a frozen self-supervised encoder, such as DINOv2~\cite{oquab2023dinov2}, substantially accelerating convergence.
Subsequent work extended alignment to the VAE~\cite{leng2025repa,yao2025reconstruction} and to class tokens of a foundation model~\cite{wu2025representation}, while iREPA~\cite{singh2025irepa} showed that the spatial structure of the teacher features, rather than global semantic quality, drives the gains.
A complementary line of work generates directly in the feature space of foundation models, either jointly with VAE latents~\cite{kouzelis2025boosting} or by replacing the VAE altogether~\cite{zheng2025diffusion,shi2025latent}.
These works use semantic representations to improve \emph{generation}.
2Symm2Flow builds on iREPA to serve \emph{understanding} as well, aligning both image and mask tokens with image features so that each mask token is anchored to the semantics of the scene it labels.

\subsection{Unified multimodal models}

UMMs unify visual understanding and generation in one network~\cite{zhang2025unified}.
Early-fusion methods tokenize images into discrete codes and train a single transformer with next-token prediction~\cite{team2024chameleon,wang2024emu3}, while hybrid approaches pair autoregressive text modeling with diffusion or masked image modeling~\cite{zhou2025transfusion,xie2025showo}.
To reduce task-representation conflicts, Janus~\cite{wu2025janus,chen2025janus} uses separate visual encoders for understanding and generation, and other work connects multimodal LLMs to diffusion decoders~\cite{pan2025transfer,deng2025bagel}.
 Generalist vision models instead cast perception as generation~\cite{wang2023images,le2025one,zhao2025diception}; SenseNova-Vision~\cite{han2026vision} further frames detection, segmentation, and depth as instruction-driven generation within a UMM.
 However, these methods treat tasks as separate conditional generation problems and ignore that perception and generation are inverse mappings of the same joint distribution.
 UniDiffuser~\cite{bao2023one} models image--text pairs with one diffusion transformer by perturbing each modality with an independent timestep.
Moreover, SemFlow~\cite{wang2024semflow} and SymmFlow~\cite{Caetano_2026} unify semantic segmentation and image synthesis, with SymmFlow extending to image-level labels~\cite{caetano2025medsymmflow}.
Unlike UniDiffuser, symmetric flows use a shared time so one modality is clean when the other is pure noise.
2Symm2Flow scales this formulation to a pretrained flow transformer~\cite{esser2024scaling} whose joint attention treats image and mask tokens as a single sequence.

\section{2Symm2Flow}
\label{sec:method}

2Symm2Flow builds symmetric flows on top of Stable Diffusion 3.5 Medium~(SD3)~\cite{esser2024scaling} and is trained in the three stages illustrated in \cref{fig:overview}. In Stage~1, the transformer learns the joint transport between images and color-coded masks, processed as a single token sequence in which tokens describing the same location share spatial coordinates. The representations of both modalities are aligned with features of a frozen vision foundation model, anchoring each mask token to the semantics of the scene it labels. In Stage~2, a lightweight segmentation decoder is aligned with the mask latents that the transformer predicts in a single function evaluation. In Stage~3, the transformer and the decoder are fine-tuned jointly, so that the predicted latents also adapt to the decoder. At inference, segmentation requires a single function evaluation, while synthesis retains multi-step integration. Finally, \cref{sec:non_symmetric} transfers these principles to a larger, non-symmetric unified model.


\subsection{Architectural Improvements}
\label{sec:architecture}

Let $z^{x}$ and $z^{m}$ denote the latents of an image and its color-coded mask, obtained with the frozen VAE of the base model, and let $\epsilon^{x}$ and $\epsilon^{m}$ be independent Gaussian noise. Following SymmFlow~\cite{Caetano_2026}, both modalities are coupled through a single time $t \in [0,1]$, such that one is clean exactly when the other is pure noise, with
\begin{equation}
  z^{x}_{t} = t\,\epsilon^{x} + (1-t)\,z^{x}, \qquad z^{m}_{t} = t\,z^{m} + (1-t)\,\epsilon^{m}.
  \label{eq:interp}
\end{equation}
Segmentation thus starts from the clean image at $t=0$, and synthesis from the clean mask at $t=1$. The flow transformer $v_\theta$ jointly predicts the velocities of both modalities, $(\hat v^{x}, \hat v^{m}) = v_\theta(z^{x}_{t}, z^{m}_{t}, t)$. The transformer $v_\theta$ is optimized using
\begin{equation}
  \mathcal{L}_{\mathrm{flow}} = \mathbb{E}\big[\lVert \hat v^{x} - (\epsilon^{x} - z^{x}) \rVert^{2} + \lVert \hat v^{m} - (z^{m} - \epsilon^{m}) \rVert^{2}\big],
  \label{eq:flow}
\end{equation}
with $t$ drawn uniformly from $[0,1]$, since each end of the trajectory serves as the initial condition for one of the two tasks, as described in \cref{sec:failed_sup}. This constitutes Stage~1 of training, which introduces the following architectural improvements.

\subsubsection{Token Separation}
\label{sec:token_separation}

\begin{figure}[t]
  \centering
  \begin{subfigure}[b]{0.49\linewidth}
    \centering
    \includegraphics{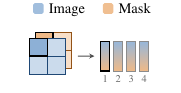}
    \caption{SymmFlow}
    \label{fig:arch_symmflow}
  \end{subfigure}\hfill
  \begin{subfigure}[b]{0.49\linewidth}
    \centering
    \includegraphics{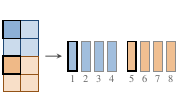}
    \caption{Token separation}
    \label{fig:arch_separation}
  \end{subfigure}\\[4pt]
  \begin{subfigure}[b]{0.49\linewidth}
    \centering
    \includegraphics{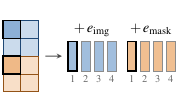}
    \caption{Modality embeddings}
    \label{fig:arch_modality}
  \end{subfigure}\hfill
  \begin{subfigure}[b]{0.49\linewidth}
    \centering
    \includegraphics{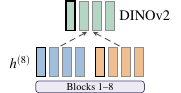}
    \caption{Representation alignment}
    \label{fig:arch_repa}
  \end{subfigure}
  \caption{Architectural improvements. Numbers denote spatial coordinates. \subref{fig:arch_symmflow}~SymmFlow embeds image and mask content in the same tokens. 2Symm2Flow \subref{fig:arch_separation}~separates them, \subref{fig:arch_modality}~shares their coordinates through modality embeddings, and \subref{fig:arch_repa}~aligns their hidden states $h^{(8)}$ with DINOv2 features of the image.}
  \label{fig:architecture}
\end{figure}

SymmFlow concatenates the image and mask latents along the channel dimension. Applied to a Diffusion Transformer (DiT), this yields patch embeddings that mix image and mask content, as illustrated in \cref{fig:arch_symmflow}. This design is ill-suited to a pretrained transformer for three reasons. First, there is no guarantee that both modalities are equally represented in the shared embedding. Second, the pretrained patch embedding and output projection must be replaced to accommodate the doubled number of channels. Third, the symmetric formulation drives the two modalities to opposite noise levels, which a shared token cannot represent independently. 2Symm2Flow instead concatenates $z^{x}_{t}$ and $z^{m}_{t}$ along the spatial axis into a single canvas, which the pretrained patch embedding converts into $N$ image tokens followed by $N$ mask tokens, as shown in \cref{fig:arch_separation}. Each token thus describes a single modality, and both modalities interact through the joint attention of the transformer.

\subsubsection{Modality Embeddings}
\label{sec:modality_embeddings}

With the positional embeddings of the base model computed over the whole canvas, a mask token is assigned the coordinates of the lower half of the canvas, and thus different coordinates from the image token describing the same location, as shown in \cref{fig:arch_separation}. This correspondence must then be learned from data. Instead, both halves receive the positional embeddings $p_n$ of a single image grid, and a learned modality embedding distinguishes them, as shown in \cref{fig:arch_modality}. The $n$-th image- and mask tokens thus receive $p_n + e_{\mathrm{img}}$ and $p_n + e_{\mathrm{mask}}$, respectively. Only the difference between both embeddings carries modality information, whereas their mean shifts every token equally. The embeddings are therefore parameterized as $e_{\mathrm{img}} = c + u$ and $e_{\mathrm{mask}} = c - u$, with $c$ initialized to zero and $u$ to small random values, so that the pretrained token distribution is barely perturbed at the start of training.

\subsubsection{Representation Alignment}
\label{sec:repa}

Features learned through velocity regression are optimized for transport rather than for semantic discrimination. To inject semantic structure, the hidden states of the transformer are aligned with the features of a frozen DINOv2 encoder~\cite{oquab2023dinov2} following iREPA~\cite{singh2025irepa}, as shown in \cref{fig:arch_repa}. 
Features extracted from the color-coded mask by a foundation model contain minimal information beyond what the mask already provides. As a result, both modalities are aligned only with image-level features instead. In this way, each mask token is enriched with the semantic context of the scene it represents. The Stage~1 objective is
\begin{equation}
  \mathcal{L}_{1} = \mathcal{L}_{\mathrm{flow}} + \lambda_{\mathrm{REPA}}\,\mathcal{L}_{\mathrm{iREPA}}.
  \label{eq:stage1}
\end{equation}


\subsection{Segmentation Decoder}
\label{sec:seg_decoder}

The VAE of the base model is trained on natural images and therefore has difficulty reconstructing the piecewise-constant patterns typical of segmentation maps. In Stage~2, we align a lightweight segmentation decoder $D$ with the mask latents predicted by the frozen transformer. Following FlowWM~\cite{porcher2026flowwm}, we approximate the clean mask latent from a single function evaluation by performing a one-step projection in the direction of the predicted velocity:
\begin{equation}
  \hat z^{m} = z^{m}_{t} + (1-t)\,\hat v^{m}.
  \label{eq:projection}
\end{equation}
At inference time, segmentation begins from the clean image at $t=0$, so $\hat z^{m}$ is recovered with a single function evaluation~(NFE). During training, however, $t$ is sampled across the full interval, which exposes the decoder to predictions of varying quality and encourages it to cover the latent space of the VAE more broadly than just the $t=0$ predictions. Additionally, half of each batch is decoded from the ground-truth latents $z^{m}$. The decoder converts latents directly into class logits and is optimized using $\mathcal{L}_{\mathrm{seg}} = \mathcal{L}_{\mathrm{CE}} + \mathcal{L}_{\mathrm{Dice}}$ with respect to the ground-truth segmentation.


\subsection{Latent Alignment}
\label{sec:post_training}

Stage~2 aligns the decoder with the predicted latents, but the latents themselves are not optimized for decoding. In Stage~3, the transformer is therefore allowed to adjust its predictions as well, in a similar spirit to Marigold~V2~\cite{pavlovic2026marigold}, which fine-tunes the diffusion transformer jointly with an unfrozen VAE decoder under pixel-space losses. Training resumes from the Stage~1 transformer and the Stage~2 decoder. In every training step, the one-step projection of \cref{eq:projection} is decoded and supervised with $\mathcal{L}_{\mathrm{seg}}$, whose gradients reach both the decoder and the transformer without requiring an additional forward pass. The flow and alignment losses are retained, keeping the predicted latents close to the latent space of the VAE and preserving synthesis quality. The final objective is
\begin{equation}
  \mathcal{L}_{3} = \mathcal{L}_{\mathrm{flow}} + \lambda_{\mathrm{REPA}}\,\mathcal{L}_{\mathrm{iREPA}} + \lambda_{\mathrm{seg}}\,\mathcal{L}_{\mathrm{seg}}.
  \label{eq:stage3}
\end{equation}


\subsection{Non-Symmetric Implementation}
\label{sec:non_symmetric}

To assess whether these principles scale beyond the symmetric formulation, they are transferred to SenseNova-Vision~\cite{han2026vision}, a 14B-parameter UMM in which each output is generated from noise, conditioned on clean text and image tokens. The model already provides what representation alignment adds to 2Symm2Flow: when segmenting, the mask tokens attend to SigLIP~\cite{siglip} features of the photo through shared attention, which anchors them to the semantics of the scene without an additional loss.
Mirroring Stage~1, the model, released for perception only, is fine-tuned jointly in both directions, generating masks from images and images from masks.
Mirroring Stages~2 and~3, the mask readout is aligned with the generator by adapting the mask encoding rather than the decoder.
A fixed palette places the colors of some classes between those of others, so that a soft edge decoded by the natural-image autoencoder can pass through a third color and leave a thin false band.
Instead, the model lists the classes present in a textual legend, ordered by area, and draws each in the color of its legend position.
We fix this sequence of colors, starting from white and continuing in farthest-point order in RGB, so that the few classes present in an image receive the most distinct colors and the legend becomes a deterministic function of the label map, learned with a cross-entropy loss.
Class identity is thus carried by text, and the map is decoded by snapping each pixel to the colors of its own legend.
\section{Experiments}
\label{sec:experiments}

\subsection{Datasets}

The model is evaluated on CelebAMask-HQ~\cite{lee2020maskgan} and COCO-Stuff~\cite{caesar2018coco}, which contain 19 and 171 classes, respectively. For the final reported results, images and semantic masks are resized so that their shorter side is 512 pixels.

\subsection{Metrics}

For semantic segmentation, we evaluate using mean intersection over union~(mIoU). We assess image generation with the Fréchet inception distance~(FID), computed on 10K generated samples~(FID-10K) for ablations and 50K samples~(FID-50K) for the baseline comparison. The inference cost of each task is reported as the NFEs.

\subsection{Implementation Details}

Full implementation and training details are provided in \cref{sec:implementation_2s2f_sup} and \cref{sec:implementation_snv_sup}.

\subsection{Ablation Studies}
\label{sec:ablation_design}

\paragraph{Architectural improvements.}
This study isolates the contribution of each architectural component in~\cref{sec:architecture}, on both datasets at 256$\times$256 pixels. Token separation applies the symmetric flow formulation, with images and masks processed as separate tokens. The components are cumulatively added: (i)~shared spatial coordinates for image and mask tokens, with a learned modality embedding; (ii)~representation alignment of both image and mask tokens with the features of the image; and (iii)~a variant in which the mask tokens are aligned with the features extracted from the color-coded mask itself. The original SymmFlow strategy~\cite{Caetano_2026}, trained in the same setting, is reported for reference. Segmentations are decoded with the SD3 VAE, using 5~NFEs on CelebAMask-HQ and 10~NFEs on COCO-Stuff.

\begin{table}[t]
    \centering
    \setlength{\tabcolsep}{6pt}
    \renewcommand{\arraystretch}{1.2}
    \newcommand{\refrow}[1]{\textcolor{black!45}{#1}}
    \newcommand{\gain}[1]{\,{\scriptsize\textcolor{green!50!black}{#1}}}
    \caption{Architectural ablation at 256$\times$256. Components are added cumulatively, with changes relative to the baseline in green. The selected configuration is highlighted in blue.}
    \label{tab:abl_arch}
    \resizebox{\columnwidth}{!}{%
    \begin{tabular}{l llll}
        \toprule
                               & \multicolumn{2}{l}{\textbf{CelebAMask-HQ}} & \multicolumn{2}{l}{\textbf{COCO-Stuff}} \\
        \cmidrule(r){2-3}\cmidrule(l){4-5}
        \textbf{Configuration} & \textbf{mIoU\,$\uparrow$} & \textbf{FID\,$\downarrow$} &\textbf{mIoU\,$\uparrow$} & \textbf{FID\,$\downarrow$} \\
        \midrule
        \refrow{SymmFlow~\cite{Caetano_2026}} & \refrow{64.0} & \refrow{10.5} & \refrow{28.6} & \refrow{20.5}\\
        \midrule
        Token separation                                 & 63.7 & \phantom{0}7.1 & 29.6 & \phantom{0}9.1 \\
        + Shared positions                       & 64.1\gain{+0.4} & \phantom{0}6.9\gain{$-$0.2} & 30.3\gain{+0.7} & \phantom{0}8.9\gain{$-$0.2}\\
        \rowcolor{blue!10}
        + iREPA~(image)                           & \textbf{64.2}\gain{+0.5} & \textbf{\phantom{0}6.4}\gain{$-$0.7} & \textbf{34.6}\gain{+5.0} & \textbf{\phantom{0}7.4}\gain{$-$1.7}\\
        \quad\textit{w/ iREPA~(image+mask)} & 64.1\gain{+0.4} & \phantom{0}6.9\gain{$-$0.2} & 32.2\gain{+2.6} & \phantom{0}7.7\gain{$-$1.4}\\
        \bottomrule
    \end{tabular}}
\end{table}

\begin{figure}[t]
    \centering
    \includegraphics[width=\columnwidth]{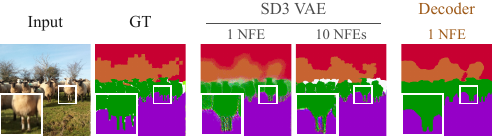}
    \caption{Visual impact of the decoder. Decoding the mask latents with the SD3 VAE produces color artifacts and spurious regions.}
    \label{fig:vae_decoding}
\end{figure}

\paragraph{Decoder \& alignment.}
This study evaluates segmentation decoding from mask latents on both datasets at 256$\times$256 pixels, using the best architecture from the previous study. As a reference, masks are decoded with the SD3 VAE, either after a single NFE or after multi-step integration. These are compared against the segmentation decoder of~\cref{sec:seg_decoder}, which maps the mask latent predicted in a single NFE directly to class probabilities. Two design choices of the decoder are examined. First, the latents it is trained on: ground-truth mask latents~(\emph{clean}), latents predicted by the frozen flow transformer~(\emph{pred}), or an equal mixture of both~(\emph{mix}). Second, its capacity, with a Small~(-S), Medium~(-M), and Large~(-L) decoder. Finally, the impact of latent alignment of~\cref{sec:post_training} is assessed.

\begin{figure*}[t]
    \centering
    \includegraphics[width=\linewidth]{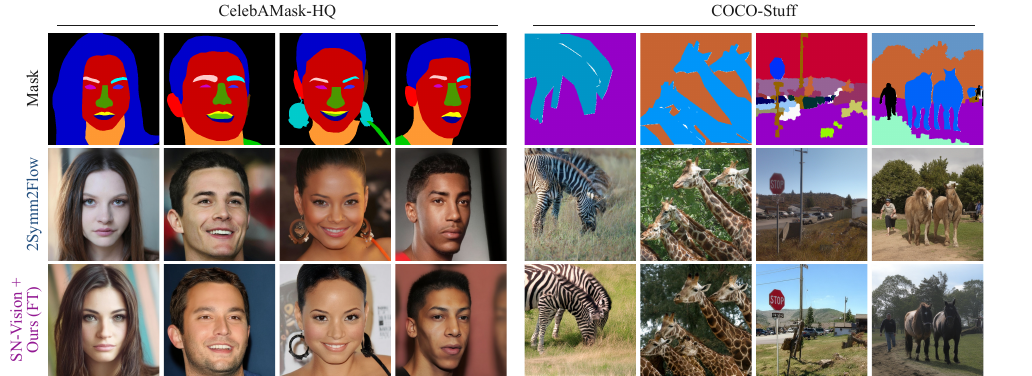}
    \caption{Uncurated examples produced by the model trained on CelebAMask-HQ (left) and COCO-Stuff (right). The top row displays the conditioning masks, while the bottom rows show the generated samples after 25~(2Symm2Flow) and 2$\times$50~(SenseNova-Vision) NFEs.}
    \label{fig:qualitative_gen}
\end{figure*}

\subsection{Baseline Comparison}

The final models are compared against three groups of methods. For semantic segmentation, DML-CSR~\cite{zheng2022decoupled} and SegFace~\cite{narayan2025segface} are used on CelebAMask-HQ, while MaskFormer~\cite{cheng2021per}, FlowSeg~\cite{wang2026rethinking}, SegFormer-B5~\cite{xie2021segformer}, and SegMan-L~\cite{fu2025segman} are used on COCO-Stuff. For semantic image synthesis 
BBDM~\cite{li2023bbdm}, ControlNet~\cite{zhang2023adding}, SDM~\cite{wang2022semantic}, SCDM~\cite{ko2024stochastic}, and SCP-Diff~\cite{gao2024scp} are considered. Finally, among unified models capable of both tasks, 2Symm2Flow is compared against SemFlow~\cite{wang2024semflow}, SymmFlow~\cite{Caetano_2026}, and SenseNova-Vision~\cite{han2026vision}. 2Symm2Flow-S, -M, and -L denote the full pipeline, including end-to-end alignment, with the Small, Medium, and Large segmentation decoder, respectively. Segmentation is obtained in 1~NFE, while synthesis uses 25~NFEs. Furthermore, SenseNova-Vision is further fine-tuned on each dataset with joint generative training and latent alignment, as described in \cref{sec:non_symmetric}. Two variants are trained, one with LoRA adapters~\cite{lora} and another with full fine-tuning. Both tasks follow the released inference settings: 50 sampling steps with text guidance at every step, evaluating the transformer twice per step (2$\times$50~NFEs). In the legend format, the legend is first generated autoregressively.
\begin{table}[t]
    \centering
    \setlength{\tabcolsep}{8pt}
    \renewcommand{\arraystretch}{1.15}
    \newcommand{\gain}[1]{\,{\scriptsize\textcolor{green!50!black}{#1}}}
    \caption{Segmentation decoder ablation at 256$\times$256~(mIoU\,$\uparrow$). Changes relative to the original autoencoder are shown in green, and the selected configurations at every stage are highlighted.}
    \label{tab:abl_decoder}
    \resizebox{\columnwidth}{!}{%
    \begin{tabular}{@{}l c cc@{}}
        \toprule
        \textbf{Configuration} & \textbf{NFEs} & \textbf{CelebAMask-HQ} & \textbf{COCO-Stuff} \\
        \midrule
        \multicolumn{4}{@{}l}{\textit{Original autoencoder}} \\
        \addlinespace[2pt]
        Decoder + palette        & 1        & 63.5\phantom{\gain{+00.0}} & 25.6\phantom{\gain{+00.0}} \\
        Decoder + palette        & 5\,/\,10 & 64.2\phantom{\gain{+00.0}} & 34.6\phantom{\gain{+00.0}} \\
        \midrule
        \multicolumn{4}{@{}l}{\textit{Training latents (Small decoder)}} \\
        \addlinespace[2pt]
        Clean                    & 1 & 76.4\gain{+12.9} & 27.2\gain{+1.6}\phantom{\gain{0}} \\
        Pred                     & 1 & 77.1\gain{+13.6} & \textbf{36.5}\gain{+10.9} \\
        \rowcolor{blue!4}
        Mix                      & 1 & \textbf{77.1}\gain{+13.6} & 35.7\gain{+10.1} \\
        \midrule
        \multicolumn{4}{@{}l}{\textit{Decoder capacity (mix latents)}} \\
        \addlinespace[2pt]
        Medium                   & 1 & 77.1\gain{+13.6} & 38.8\gain{+13.2} \\
        \rowcolor{blue!7}
        Large                    & 1 & \textbf{77.3}\gain{+13.8} & \textbf{39.3}\gain{+13.7} \\
        \midrule
        \multicolumn{4}{@{}l}{\textit{End-to-end alignment}} \\
        \addlinespace[2pt]
        \rowcolor{blue!10}
        Large + alignment     & 1 & \textbf{77.9}\gain{+14.4} & \textbf{43.2}\gain{+17.6} \\
        \bottomrule
    \end{tabular}}
\end{table}

\section{Results \& Discussion}
\label{sec:results}

\begin{table*}[t]
    \centering
    \setlength{\tabcolsep}{8pt}
    \let\oldxmark\xmark
    \renewcommand{\xmark}{\textcolor{black!40}{\oldxmark}}
    \renewcommand{\arraystretch}{1.15}
    \caption{Comparison of semantic segmentation and semantic image synthesis on CelebAMask-HQ and COCO-Stuff. \emph{NFEs} is the number of function evaluations at inference. ---\,not available; \xmark~method cannot perform the task. Best results are in \textbf{bold}, second best are \underline{underlined}.}
    \label{tab:sys_results}
    \resizebox{\linewidth}{!}{%
    \begin{tabular}{@{}l ccc ccc@{}}
        \toprule
        & & \multicolumn{2}{c}{\textbf{Semantic Segmentation~(mIoU\,$\uparrow$)}}
        & & \multicolumn{2}{c}{\textbf{Semantic Image Synthesis~(FID\,$\downarrow$)}} \\
        \cmidrule(r){2-4} \cmidrule(l){5-7}
        \textbf{Method} & NFEs & CelebAMask-HQ & COCO-Stuff
        & NFEs & CelebAMask-HQ & COCO-Stuff \\
        \midrule
 
        \multicolumn{7}{@{}l}{\textit{Segmentation models}} \\
        \addlinespace[2pt]
        DML-CSR~\cite{zheng2022decoupled}    & 1 & 77.8 & ---  & \xmark & \xmark & \xmark \\
        SegFace~\cite{narayan2025segface}    & 1 & \textbf{81.6} & --- & \xmark & \xmark & \xmark \\
        MaskFormer~\cite{cheng2021per}       & 1 & ---  & 37.1 & \xmark & \xmark & \xmark \\
        FlowSeg~\cite{wang2026rethinking}    & 10& ---  & 44.9 & \xmark & \xmark & \xmark \\
        SegFormer-B5~\cite{xie2021segformer}    & 1 & ---  & 46.7 & \xmark & \xmark & \xmark \\
        SegMan-L~\cite{fu2025segman}        & 1 & ---  & \underline{48.8} & \xmark & \xmark & \xmark \\
        \midrule
 
        \multicolumn{7}{@{}l}{\textit{Generative models}} \\
        \addlinespace[2pt]
        BBDM~\cite{li2023bbdm}               & \xmark & \xmark & \xmark & 200  & 21.4 & --- \\
        ControlNet~\cite{zhang2023adding}    & \xmark & \xmark & \xmark & 20   & 24.0 & 36.6 \\
        SDM~\cite{wang2022semantic}          & \xmark & \xmark & \xmark & 1000 & 18.8 & 15.9 \\
        SCDM~\cite{ko2024stochastic}         & \xmark & \xmark & \xmark & 250  & 17.4 & 15.3 \\
        SCP-Diff~\cite{gao2024scp}           & \xmark & \xmark & \xmark & 800  & ---   & 11.3\\
        \midrule
 
        \multicolumn{7}{@{}l}{\textit{Unified multimodal models}} \\
        \addlinespace[2pt]
        SemFlow~\cite{wang2024semflow}        & 25 & 69.4 & 35.7 & 25 & 32.6 & 90.0 \\
        SymmFlow~\cite{Caetano_2026}          & 25 & 69.3 & 39.6 & 25 & 11.9 & 7.0\\
        SenseNova-Vision~(\emph{0-shot})~\cite{han2026vision}       & 2$\times$50 & 14.5 & 36.2 & 2$\times$50 & 71.8 & 79.1 \\
        \rowcolor{blue!4} 2Symm2Flow-S (Ours) & 1 & \underline{80.5} & 43.7 & 25 & \textbf{4.9} & \underline{5.9} \\
        \rowcolor{blue!7} 2Symm2Flow-M (Ours) & 1 & 80.4 & 46.2 & 25 & 5.1 & \underline{5.9} \\
        \rowcolor{blue!10} 2Symm2Flow-L (Ours) & 1 & \underline{80.5} & 45.8 & 25 & \underline{5.0} & 6.0 \\
        \midrule
        \rowcolor{purple!8} SenseNova-Vision~\cite{han2026vision} + Ours~(\emph{LoRA}) & 2$\times$50 & 77.6 & 48.0 & 2$\times$50 & 11.7 & 6.9 \\
        \rowcolor{purple!14} SenseNova-Vision~\cite{han2026vision} + Ours~(\emph{Full}) & 2$\times$50 & 78.6 & \textbf{49.2} & 2$\times$50 & 6.6 & \textbf{5.3} \\
        \bottomrule
    \end{tabular}%
    }
\end{table*}

\subsection{Ablation Studies}
\label{sec:ablation_results}

\paragraph{Architectural improvements.}
\Cref{tab:abl_arch} shows that each retained component improves both tasks on both datasets. Introducing token separation significantly decreases the FID compared to the original SymmFlow approach, cutting it by more than half on COCO-Stuff. Shared coordinates and iREPA improve the baseline mIoU by 5.0 on COCO-Stuff and lower its FID by 1.7. However, aligning the mask tokens with the features of the color-coded mask degrades both tasks. The features of the real image enrich the mask tokens with the semantic context of the scene they label, whereas features extracted from a color-coded mask carry little information. 

\paragraph{Decoder \& latent alignment.}
A task-specific segmentation decoder yields the biggest gains, as reported in \cref{tab:abl_decoder}. Using the original SD3 VAE, a single NFE underperforms compared to multi-step integration. Training a decoder on predicted latents bridges this gap and even outperforms multi-step integration on both datasets. This indicates that the one-step prediction contains useful information, but an autoencoder trained on natural images cannot reliably decode it. Training with a mix of predicted and ground-truth latents matches this performance while reducing training costs, since only a subset of each batch is processed by the frozen transformer; we therefore choose this approach. Increasing decoder capacity helps mainly on COCO-Stuff, which includes 171 classes, and end-to-end latent alignment further boosts results on both datasets. In total, the final setup improves the original autoencoder’s one-step mIoU by 14.4 on CelebAMask-HQ and 17.6 on COCO-Stuff.

This difference is visualized in \cref{fig:vae_decoding}. After one NFE, the SD3 VAE merges adjacent classes into colors not in the palette. Multi-step integration makes the masks crisper but adds false regions. By contrast, our decoder delivers sharp boundaries without these artifacts from a single NFE.

\subsection{Baseline Comparison}
\label{sec:baseline_results}

As shown in \cref{tab:sys_results}, 2Symm2Flow outperforms all previous generative and unified models in semantic image synthesis, improving the FID on CelebAMask-HQ from 11.9 to 4.9. At the same time, it segments an image in a single NFE with performance close to that of dedicated segmentation models, within 1.1\%~mIoU of SegFace on CelebAMask-HQ and 0.5\%~mIoU of SegFormer-B5 on COCO-Stuff.

\begin{figure*}[t]
    \centering
    \includegraphics[width=\linewidth]{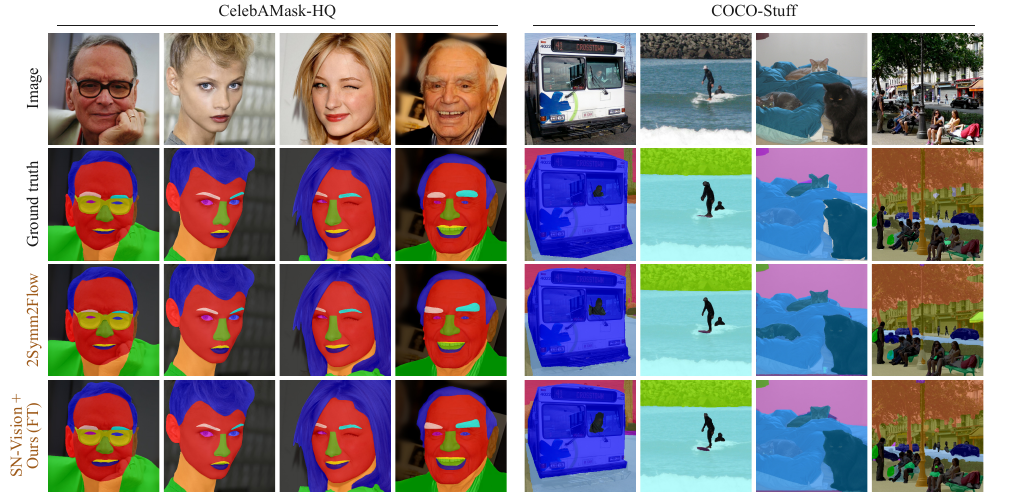}
    \caption{Uncurated segmentations on CelebAMask-HQ (left) and COCO-Stuff (right). The rows show the input image, the ground truth, and the predictions of 2Symm2Flow~(1~NFE) and SenseNova-Vision + Ours~(2$\times$50~NFEs).}
    \label{fig:qualitative_seg}
\end{figure*}

Applying the same principles to SenseNova-Vision, as per \cref{sec:non_symmetric}, yields a strong unified model, with an FID of 5.3 and an mIoU of 49.2 on COCO-Stuff, outperforming all dedicated segmentation models in \cref{tab:sys_results}. Together with 2Symm2Flow, it is the only method in the upper-right region of \cref{fig:plot_summary}, showing that these principles scale beyond the symmetric formulation. This comes at a high computational cost, as SenseNova-Vision requires about ten seconds per segmentation, compared to tens of milliseconds for 2Symm2Flow, as reported in \cref{tab:latency_sup}.

SenseNova-Vision also supports a central argument of this work: a mask representation that is not aligned with the latent space of the generator limits segmentation. Replacing the fixed color palette with the colors chosen by SenseNova-Vision for each class in every image, combined with our improvement of this selection, raises the mIoU of the LoRA variant on COCO-Stuff from 44.7 to 48.0, as shown in \cref{tab:snv}. 2Symm2Flow achieves this through a segmentation decoder while retaining one-step segmentation.

The samples in \cref{fig:qualitative_gen} show that 2Symm2Flow generates faces with considerably richer detail, such as hair strands and skin texture. On COCO-Stuff, the samples from SenseNova-Vision are slightly more detailed, at the cost of twice the NFEs. The effect of the number of NFEs and the sampling diversity is analyzed in \cref{sec:step_gen_sup,sec:div_sup}.

As illustrated in \cref{fig:qualitative_seg}, both models produce accurate masks on CelebAMask-HQ. On COCO-Stuff, SenseNova-Vision can produce finer-grained segmentations in complex scenes, such as the example on the right, where 2Symm2Flow fails to capture the lamp post. Interestingly, the third image shows three cats, but only two are labeled. 2Symm2Flow segments all three, while SenseNova-Vision mirrors the given annotation. Since COCO is often in large training corpora, this may indicate SenseNova-Vision saw these annotations during pretraining. The effect of the number of NFEs on segmentation is analyzed in \cref{sec:step_seg_sup}.
\section{Limitations \& Future Work}
\label{sec:future}

This work focuses on optimizing performance in semantic segmentation and semantic image synthesis, with a closed set of classes per dataset. Extending to additional dense prediction tasks, such as depth estimation, surface normal estimation, and panoptic segmentation, is a natural next step. Integrating these capabilities within a single prompt-driven model could further enable referring and open-vocabulary segmentation. 
Letting the model choose mask colors, as in SenseNova-Vision, fits this setting since the output encoding can follow the prompt. Moreover, the best results on COCO-Stuff are obtained with SenseNova-Vision, a large model that requires 100~NFEs per segmentation; making such models more efficient is essential for their practical use. Finally, whether the symmetric formulation, which couples images and masks through a single shared time, also benefits large UMMs remains to be explored. The failed experiments in \cref{sec:failed_sup} may further guide future work.

\section{Conclusion}
\label{sec:conclusions}

This work introduced 2Symm2Flow, a unified flow model for semantic segmentation and semantic image synthesis built on a pretrained text-to-image flow transformer. Rather than treating the understanding gap of unified models as an inherent cost of sharing a single network, we traced it to two misalignments: generative features that lack the spatially resolved semantics required for understanding and a mask representation that is decoded by an autoencoder trained on natural images. Aligning the representations of image and mask tokens with a vision foundation model, and aligning the mask latents with a segmentation decoder trained end-to-end with the transformer, enabled accurate segmentation in a single function evaluation and also improved generation, setting a new state-of-the-art in synthesis on CelebAMask-HQ. The same core methods transfer to a larger, non-symmetric unified model, which achieves the best segmentation and synthesis results on COCO-Stuff. They thus form a scalable and extensible set of principles, yielding both efficient models that segment in a single function evaluation and larger models of higher quality. These results show that understanding and generation need not compete for capacity, and that properly aligned representations allow each task to benefit from the other. Further exploring these principles across modalities, formulations, and model scales is a promising step towards truly general unified models for visual perception and generation.

\section*{LLM Usage Statement}

The authors used Claude~(Anthropic), an LLM assistant, accessed through Claude Code. In the writing, it was used to draft and edit text in the main paper and the supplementary material, including wording and grammar, and to check the consistency of the text with the tables and cross-references. It was also used to generate draft figures and to refine the related work, code, and experiments written by the authors. All outputs were reviewed, edited, and approved by the authors. No LLM was used for data, research ideas, or conclusions, and the manuscript was not submitted to an LLM for reviewer-style feedback. The authors take full responsibility for the paper.

\section*{Acknowledgments}

The authors acknowledge the Supercomputing Center of the Eindhoven University of Technology \href{https://supercomputing.tue.nl}{(www.supercomputing.tue.nl/)} for providing access to and assistance with the various computing resources available. This work used the Dutch national e-infrastructure with the support of the SURF Cooperative using grant EINF-18009.
{
    \small
    \bibliographystyle{ieeenat_fullname}
    \bibliography{main}

@String(CVPR= {IEEE Conf. Comput. Vis. Pattern Recog.})

@String(AAAI = {AAAI})

@String(CVPR  = {CVPR})

@inproceedings{lee2020maskgan,
  title={Maskgan: Towards diverse and interactive facial image manipulation},
  author={Lee, Cheng-Han and Liu, Ziwei and Wu, Lingyun and Luo, Ping},
  booktitle={2020 IEEE/CVF Conference on Computer Vision and Pattern Recognition (CVPR)},
  pages={5548--5557},
  year={2020},
  organization={IEEE}
}

@article{wang2026rethinking,
  title={Rethinking Vector Field Learning for Generative Segmentation},
  author={Wang, Chaoyang and Liang, Yaobo and Peng, Boci and Duan, Fan and Wang, Jingdong and Tong, Yunhai},
  journal={arXiv preprint arXiv:2603.19218},
  year={2026}
}

@inproceedings{fu2025segman,
  title={SegMAN: Omni-scale context modeling with state space models and local attention for semantic segmentation},
  author={Fu, Yunxiang and Lou, Meng and Yu, Yizhou},
  booktitle={2025 IEEE/CVF Conference on Computer Vision and Pattern Recognition (CVPR)},
  pages={19077--19087},
  year={2025},
  organization={IEEE}
}

@article{ko2024stochastic,
  title={Stochastic conditional diffusion models for robust semantic image synthesis},
  author={Ko, Juyeon and Kong, Inho and Park, Dogyun and Kim, Hyunwoo J},
  journal={arXiv preprint arXiv:2402.16506},
  year={2024}
}

@inproceedings{gao2024scp,
  title={SCP-Diff: Spatial-Categorical Joint Prior for Diffusion Based Semantic Image Synthesis},
  author={Gao, Huan-ang and Gao, Mingju and Li, Jiaju and Li, Wenyi and Zhi, Rong and Tang, Hao and Zhao, Hao},
  booktitle={European Conference on Computer Vision},
  pages={37--54},
  year={2024},
  organization={Springer}
}

@inproceedings{zheng2022decoupled,
  title={Decoupled multi-task learning with cyclical self-regulation for face parsing},
  author={Zheng, Qingping and Deng, Jiankang and Zhu, Zheng and Li, Ying and Zafeiriou, Stefanos},
  booktitle={Proceedings of the IEEE/CVF Conference on Computer Vision and Pattern Recognition},
  pages={4156--4165},
  year={2022}
}

@inproceedings{narayan2025segface,
  title={Segface: Face segmentation of long-tail classes},
  author={Narayan, Kartik and Vs, Vibashan and Patel, Vishal M},
  booktitle={Proceedings of the AAAI Conference on Artificial Intelligence},
  volume={39},
  number={6},
  pages={6182--6190},
  year={2025}
}

@inproceedings{wang2018high,
  title={High-resolution image synthesis and semantic manipulation with conditional gans},
  author={Wang, Ting-Chun and Liu, Ming-Yu and Zhu, Jun-Yan and Tao, Andrew and Kautz, Jan and Catanzaro, Bryan},
  booktitle={Proceedings of the IEEE Conference on Computer Vision and Pattern Recognition},
  pages={8798--8807},
  year={2018}
}

@article{wang2022semantic,
  title={Semantic image synthesis via diffusion models},
  author={Wang, Weilun and Bao, Jianmin and Zhou, Wengang and Chen, Dongdong and Chen, Dong and Yuan, Lu and Li, Houqiang},
  journal={arXiv preprint arXiv:2207.00050},
  year={2022}
}

@inproceedings{zhang2023adding,
  title={Adding conditional control to text-to-image diffusion models},
  author={Zhang, Lvmin and Rao, Anyi and Agrawala, Maneesh},
  booktitle={Proceedings of the IEEE/CVF International Conference on Computer Vision},
  pages={3836--3847},
  year={2023}
}

@inproceedings{li2023bbdm,
  title={Bbdm: Image-to-image translation with brownian bridge diffusion models},
  author={Li, Bo and Xue, Kaitao and Liu, Bin and Lai, Yu-Kun},
  booktitle={Proceedings of the IEEE/CVF Conference on Computer Vision and Pattern Recognition},
  pages={1952--1961},
  year={2023}
}

@inproceedings{wang2021image,
  title={Image synthesis via semantic composition},
  author={Wang, Yi and Qi, Lu and Chen, Ying-Cong and Zhang, Xiangyu and Jia, Jiaya},
  booktitle={Proceedings of the IEEE/CVF International Conference on Computer Vision},
  pages={13749--13758},
  year={2021}
}

@inproceedings{park2019semantic,
  title={Semantic image synthesis with spatially-adaptive normalization},
  author={Park, Taesung and Liu, Ming-Yu and Wang, Ting-Chun and Zhu, Jun-Yan},
  booktitle={Proceedings of the IEEE/CVF Conference on Computer Vision and Pattern Recognition},
  pages={2337--2346},
  year={2019}
}

@article{wang2024semflow,
  title={Semflow: Binding semantic segmentation and image synthesis via rectified flow},
  author={Wang, Chaoyang and Li, Xiangtai and Qi, Lu and Ding, Henghui and Tong, Yunhai and Yang, Ming-Hsuan},
  journal={Advances in Neural Information Processing Systems},
  volume={37},
  pages={138981--139001},
  year={2024}
}

@inproceedings{caesar2018coco,
  title={Coco-stuff: Thing and stuff classes in context},
  author={Caesar, Holger and Uijlings, Jasper and Ferrari, Vittorio},
  booktitle={Proceedings of the IEEE Conference on Computer Vision and Pattern Recognition},
  pages={1209--1218},
  year={2018}
}

@article{xie2021segformer,
  title={SegFormer: Simple and efficient design for semantic segmentation with transformers},
  author={Xie, Enze and Wang, Wenhai and Yu, Zhiding and Anandkumar, Anima and Alvarez, Jose M and Luo, Ping},
  journal={Advances in Neural Information Processing Systems},
  volume={34},
  pages={12077--12090},
  year={2021}
}

@inproceedings{cheng2022masked,
  title={Masked-attention mask transformer for universal image segmentation},
  author={Cheng, Bowen and Misra, Ishan and Schwing, Alexander G and Kirillov, Alexander and Girdhar, Rohit},
  booktitle={Proceedings of the IEEE/CVF Conference on Computer Vision and Pattern Recognition},
  pages={1290--1299},
  year={2022}
}

@article{cheng2021per,
  title={Per-pixel classification is not all you need for semantic segmentation},
  author={Cheng, Bowen and Schwing, Alex and Kirillov, Alexander},
  journal={Advances in Neural Information Processing Systems},
  volume={34},
  pages={17864--17875},
  year={2021}
}

@inproceedings{caetano2025medsymmflow,
  title={MedSymmFlow: Bridging Generative Modeling and Classification in Medical Imaging Through Symmetrical Flow Matching},
  author={Caetano, Francisco and Abdi, Lemar and Viviers, Christiaan and Valiuddin, Amaan and van der Sommen, Fons},
  booktitle={MICCAI Workshop on Deep Generative Models},
  pages={35--45},
  year={2025},
  organization={Springer}
}

@article{Caetano_2026,
   title={Symmetrical Flow Matching: Unified Image Generation, Segmentation, and Classification with Score-Based Generative Models},
   volume={40},
   ISSN={2159-5399},
   url={http://dx.doi.org/10.1609/aaai.v40i4.37236},
   DOI={10.1609/aaai.v40i4.37236},
   number={4},
   journal={Proceedings of the AAAI Conference on Artificial Intelligence},
   publisher={Association for the Advancement of Artificial Intelligence (AAAI)},
   author={Caetano, Francisco and Viviers, Christiaan and With, Peter H.N. de and Van der Sommen, Fons},
   year={2026},
   month=Mar, pages={2498–2506} }

@article{team2024chameleon,
  title={Chameleon: Mixed-modal early-fusion foundation models},
  author={{Chameleon Team}},
  journal={arXiv preprint arXiv:2405.09818},
  year={2024}
}

@inproceedings{zhou2025transfusion,
  title={Transfusion: Predict the next token and diffuse images with one multi-modal model},
  author={Zhou, Chunting and Yu, Lili and Babu, Arun and Tirumala, Kushal and Yasunaga, Michihiro and Shamis, Leonid and Kahn, Jacob and Ma, Xuezhe and Zettlemoyer, Luke and Levy, Omer},
  booktitle={International Conference on Learning Representations},
  year={2025}
}

@inproceedings{xie2025showo,
  title={Show-o: One single transformer to unify multimodal understanding and generation},
  author={Xie, Jinheng and Mao, Weijia and Bai, Zechen and Zhang, David Junhao and Wang, Weihao and Lin, Kevin Qinghong and Gu, Yuchao and Chen, Zhijie and Yang, Zhenheng and Shou, Mike Zheng},
  booktitle={International Conference on Learning Representations},
  year={2025}
}

@inproceedings{wu2025janus,
  title={Janus: Decoupling visual encoding for unified multimodal understanding and generation},
  author={Wu, Chengyue and Chen, Xiaokang and Wu, Zhiyu and Ma, Yiyang and Liu, Xingchao and Pan, Zizheng and Liu, Wen and Xie, Zhenda and Yu, Xingkai and Ruan, Chong and Luo, Ping},
  booktitle={Proceedings of the IEEE/CVF Conference on Computer Vision and Pattern Recognition},
  pages={12966--12977},
  year={2025}
}

@article{chen2025janus,
  title={Janus-Pro: Unified multimodal understanding and generation with data and model scaling},
  author={Chen, Xiaokang and Wu, Zhiyu and Liu, Xingchao and Pan, Zizheng and Liu, Wen and Xie, Zhenda and Yu, Xingkai and Ruan, Chong},
  journal={arXiv preprint arXiv:2501.17811},
  year={2025}
}

@article{deng2025bagel,
  title={Emerging properties in unified multimodal pretraining},
  author={Deng, Chaorui and Zhu, Deyao and Li, Kunchang and Gou, Chenhui and Li, Feng and Wang, Zeyu and Zhong, Shu and Yu, Weihao and Nie, Xiaonan and Song, Ziang and Shi, Guang and Fan, Haoqi},
  journal={arXiv preprint arXiv:2505.14683},
  year={2025}
}

@article{zhang2025unified,
  title={Unified multimodal understanding and generation models: Advances, challenges, and opportunities},
  author={Zhang, Xinjie and Guo, Jintao and Zhao, Shanshan and Fu, Minghao and Duan, Lunhao and Wang, Guo-Hua and Chen, Qing-Guo and Xu, Zhao and Luo, Weihua and Zhang, Kaifu},
  journal={arXiv preprint arXiv:2505.02567},
  year={2025}
}

@inproceedings{baranchuk2022label,
  title={Label-efficient semantic segmentation with diffusion models},
  author={Baranchuk, Dmitry and Rubachev, Ivan and Voynov, Andrey and Khrulkov, Valentin and Babenko, Artem},
  booktitle={International Conference on Learning Representations},
  year={2022}
}

@inproceedings{zhao2023unleashing,
  title={Unleashing text-to-image diffusion models for visual perception},
  author={Zhao, Wenliang and Rao, Yongming and Liu, Zuyan and Liu, Benlin and Zhou, Jie and Lu, Jiwen},
  booktitle={Proceedings of the IEEE/CVF International Conference on Computer Vision},
  pages={5729--5739},
  year={2023}
}

@inproceedings{ke2024repurposing,
  title={Repurposing diffusion-based image generators for monocular depth estimation},
  author={Ke, Bingxin and Obukhov, Anton and Huang, Shengyu and Metzger, Nando and Daudt, Rodrigo Caye and Schindler, Konrad},
  booktitle={Proceedings of the IEEE/CVF Conference on Computer Vision and Pattern Recognition},
  pages={9492--9502},
  year={2024}
}

@inproceedings{lipman2023flow,
  title={Flow matching for generative modeling},
  author={Lipman, Yaron and Chen, Ricky T. Q. and Ben-Hamu, Heli and Nickel, Maximilian and Le, Matt},
  booktitle={International Conference on Learning Representations},
  year={2023}
}

@inproceedings{liu2023flow,
  title={Flow straight and fast: Learning to generate and transfer data with rectified flow},
  author={Liu, Xingchao and Gong, Chengyue and Liu, Qiang},
  booktitle={International Conference on Learning Representations},
  year={2023}
}

@inproceedings{albergo2023building,
  title={Building normalizing flows with stochastic interpolants},
  author={Albergo, Michael S. and Vanden-Eijnden, Eric},
  booktitle={International Conference on Learning Representations},
  year={2023}
}

@inproceedings{yu2025repa,
  title={Representation alignment for generation: Training diffusion transformers is easier than you think},
  author={Yu, Sihyun and Kwak, Sangkyung and Jang, Huiwon and Jeong, Jongheon and Huang, Jonathan and Shin, Jinwoo and Xie, Saining},
  booktitle={International Conference on Learning Representations},
  year={2025}
}

@article{oquab2023dinov2,
  title={{DINOv2}: Learning robust visual features without supervision},
  author={Oquab, Maxime and Darcet, Timoth{\'e}e and Moutakanni, Th{\'e}o and Vo, Huy V. and Szafraniec, Marc and Khalidov, Vasil and Fernandez, Pierre and Haziza, Daniel and Massa, Francisco and El-Nouby, Alaaeldin and others},
  journal={arXiv preprint arXiv:2304.07193},
  year={2023}
}

@inproceedings{garcia2025fine,
  title={Fine-tuning image-conditional diffusion models is easier than you think},
  author={Garcia, Gonzalo Martin and Abou Zeid, Karim and Schmidt, Christian and de Geus, Daan and Hermans, Alexander and Leibe, Bastian},
  booktitle={Proceedings of the IEEE/CVF Winter Conference on Applications of Computer Vision},
  pages={753--762},
  year={2025}
}

@inproceedings{he2025lotus,
  title={Lotus: Diffusion-based visual foundation model for high-quality dense prediction},
  author={He, Jing and Li, Haodong and Yin, Wei and Liang, Yixun and Li, Leheng and Zhou, Kaiqiang and Zhang, Hongbo and Liu, Bingbing and Chen, Ying-Cong},
  booktitle={International Conference on Learning Representations},
  year={2025}
}

@inproceedings{esser2024scaling,
  title={Scaling rectified flow transformers for high-resolution image synthesis},
  author={Esser, Patrick and Kulal, Sumith and Blattmann, Andreas and Entezari, Rahim and M{\"u}ller, Jonas and Saini, Harry and Levi, Yam and Lorenz, Dominik and Sauer, Axel and Boesel, Frederic and others},
  booktitle={International Conference on Machine Learning},
  pages={12606--12633},
  year={2024}
}

@article{han2026vision,
  title={Vision as unified multimodal generation},
  author={Han, Xiaoyang and Li, Jianhua and Deng, Kewang and Chen, Zukai and Shi, Xuanke and Wang, Sihan and Li, Boxuan and Wang, Linyan and Xie, Siyi and You, Xin and Quan, Jinsheng and Cai, Zhongang and Diao, Haiwen and Liu, Ziwei and Yang, Lei and Lin, Dahua and Wang, Quan},
  journal={arXiv preprint arXiv:2607.06560},
  year={2026}
}

@article{singh2025irepa,
  title={What matters for representation alignment: Global information or spatial structure?},
  author={Singh, Jaskirat and Leng, Xingjian and Wu, Zongze and Zheng, Liang and Zhang, Richard and Shechtman, Eli and Xie, Saining},
  journal={arXiv preprint arXiv:2512.10794},
  year={2025}
}

@inproceedings{ding2023mevis,
  title={{MeViS}: A large-scale benchmark for video segmentation with motion expressions},
  author={Ding, Henghui and Liu, Chang and He, Shuting and Jiang, Xudong and Loy, Chen Change},
  booktitle={Proceedings of the IEEE/CVF International Conference on Computer Vision},
  pages={2694--2703},
  year={2023}
}

@article{amit2021segdiff,
  title={{SegDiff}: Image segmentation with diffusion probabilistic models},
  author={Amit, Tomer and Shaharbany, Tal and Nachmani, Eliya and Wolf, Lior},
  journal={arXiv preprint arXiv:2112.00390},
  year={2021}
}

@inproceedings{gu2024diffusioninst,
  title={{DiffusionInst}: Diffusion model for instance segmentation},
  author={Gu, Zhangxuan and Chen, Haoxing and Xu, Zhuoer and Lan, Jun and Meng, Changhua and Wang, Weiqiang},
  booktitle={IEEE International Conference on Acoustics, Speech and Signal Processing},
  year={2024}
}

@inproceedings{wang2024explore,
  title={Explore in-context segmentation via latent diffusion models},
  author={Wang, Chaoyang and Li, Xiangtai and Ding, Henghui and Qi, Lu and Zhang, Jiangning and Tong, Yunhai and Loy, Chen Change and Yan, Shuicheng},
  booktitle={Proceedings of the AAAI Conference on Artificial Intelligence},
  volume={39},
  number={7},
  pages={7545--7553},
  year={2025}
}

@inproceedings{li2019diverse,
  title={Diverse image synthesis from semantic layouts via conditional {IMLE}},
  author={Li, Ke and Zhang, Tianhao and Malik, Jitendra},
  booktitle={Proceedings of the IEEE/CVF International Conference on Computer Vision},
  pages={4220--4229},
  year={2019}
}

@inproceedings{liu2019learning,
  title={Learning to predict layout-to-image conditional convolutions for semantic image synthesis},
  author={Liu, Xihui and Yin, Guojun and Shao, Jing and Wang, Xiaogang and Li, Hongsheng},
  booktitle={Advances in Neural Information Processing Systems},
  volume={32},
  year={2019}
}

@inproceedings{lv2022semantic,
  title={Semantic-shape adaptive feature modulation for semantic image synthesis},
  author={Lv, Zhengyao and Li, Xiaoming and Niu, Zhenxing and Cao, Bing and Zuo, Wangmeng},
  booktitle={Proceedings of the IEEE/CVF Conference on Computer Vision and Pattern Recognition},
  year={2022}
}

@inproceedings{zhu2017unpaired,
  title={Unpaired image-to-image translation using cycle-consistent adversarial networks},
  author={Zhu, Jun-Yan and Park, Taesung and Isola, Phillip and Efros, Alexei A.},
  booktitle={Proceedings of the IEEE International Conference on Computer Vision},
  pages={2223--2232},
  year={2017}
}

@inproceedings{isola2017image,
  title={Image-to-image translation with conditional adversarial networks},
  author={Isola, Phillip and Zhu, Jun-Yan and Zhou, Tinghui and Efros, Alexei A.},
  booktitle={Proceedings of the IEEE Conference on Computer Vision and Pattern Recognition},
  pages={1125--1134},
  year={2017}
}

@inproceedings{leng2025repa,
  title={{REPA-E}: Unlocking {VAE} for end-to-end tuning of latent diffusion transformers},
  author={Leng, Xingjian and Singh, Jaskirat and Hou, Yunzhong and Xing, Zhenchang and Xie, Saining and Zheng, Liang},
  booktitle={Proceedings of the IEEE/CVF International Conference on Computer Vision},
  pages={18262--18272},
  year={2025}
}

@inproceedings{yao2025reconstruction,
  title={Reconstruction vs. generation: Taming optimization dilemma in latent diffusion models},
  author={Yao, Jingfeng and Yang, Bin and Wang, Xinggang},
  booktitle={Proceedings of the IEEE/CVF Conference on Computer Vision and Pattern Recognition},
  pages={15703--15712},
  year={2025}
}

@inproceedings{wu2025representation,
  title={Representation entanglement for generation: Training diffusion transformers is much easier than you think},
  author={Wu, Ge and Zhang, Shen and Shi, Ruijing and Gao, Shanghua and Chen, Zhenyuan and Wang, Lei and Chen, Zhaowei and Gao, Hongcheng and Tang, Yao and Yang, Jian and Cheng, Ming-Ming and Li, Xiang},
  booktitle={Advances in Neural Information Processing Systems},
  year={2025}
}

@inproceedings{kouzelis2025boosting,
  title={Boosting generative image modeling via joint image-feature synthesis},
  author={Kouzelis, Theodoros and Karypidis, Efstathios and Kakogeorgiou, Ioannis and Gidaris, Spyros and Komodakis, Nikos},
  booktitle={Advances in Neural Information Processing Systems},
  year={2025}
}

@inproceedings{zheng2025diffusion,
  title={Diffusion transformers with representation autoencoders},
  author={Zheng, Boyang and Ma, Nanye and Tong, Shengbang and Xie, Saining},
  booktitle={International Conference on Learning Representations},
  year={2026}
}

@inproceedings{shi2025latent,
  title={Latent diffusion model without variational autoencoder},
  author={Shi, Minglei and Wang, Haolin and Zheng, Wenzhao and Yuan, Ziyang and Wu, Xiaoshi and Wang, Xintao and Wan, Pengfei and Zhou, Jie and Lu, Jiwen},
  booktitle={International Conference on Learning Representations},
  year={2026}
}

@article{wang2024emu3,
  title={{Emu3}: Next-token prediction is all you need},
  author={Wang, Xinlong and Zhang, Xiaosong and Luo, Zhengxiong and Sun, Quan and Cui, Yufeng and Wang, Jinsheng and others},
  journal={arXiv preprint arXiv:2409.18869},
  year={2024}
}

@article{pan2025transfer,
  title={Transfer between modalities with {MetaQueries}},
  author={Pan, Xichen and Shukla, Satya Narayan and Singh, Aashu and Zhao, Zhuokai and Mishra, Shlok Kumar and Wang, Jialiang and Xu, Zhiyang and Chen, Jiuhai and Li, Kunpeng and Juefei-Xu, Felix and Hou, Ji and Xie, Saining},
  journal={arXiv preprint arXiv:2504.06256},
  year={2025}
}

@article{diao2026sensenova,
  title={{SenseNova-U1}: Unifying multimodal understanding and generation with {NEO-unify} architecture},
  author={Diao, Haiwen and Wu, Penghao and Deng, Hanming and Wang, Jiahao and Bai, Shihao and Wu, Silei and others},
  journal={arXiv preprint arXiv:2605.12500},
  year={2026}
}

@inproceedings{wang2023images,
  title={Images speak in images: A generalist painter for in-context visual learning},
  author={Wang, Xinlong and Wang, Wen and Cao, Yue and Shen, Chunhua and Huang, Tiejun},
  booktitle={Proceedings of the IEEE/CVF Conference on Computer Vision and Pattern Recognition},
  pages={6830--6839},
  year={2023}
}

@inproceedings{le2025one,
  title={One diffusion to generate them all},
  author={Le, Duong H. and Pham, Tuan and Lee, Sangho and Clark, Christopher and Kembhavi, Aniruddha and Mandt, Stephan and Krishna, Ranjay and Lu, Jiasen},
  booktitle={Proceedings of the IEEE/CVF Conference on Computer Vision and Pattern Recognition},
  pages={2671--2682},
  year={2025}
}

@inproceedings{zhao2025diception,
  title={{DICEPTION}: A generalist diffusion model for visual perceptual tasks},
  author={Zhao, Canyu and Sun, Yanlong and Liu, Mingyu and Zheng, Huanyi and Zhu, Muzhi and Zhao, Zhiyue and Chen, Hao and He, Tong and Shen, Chunhua},
  booktitle={Advances in Neural Information Processing Systems},
  year={2025}
}

@inproceedings{bao2023one,
  title={One transformer fits all distributions in multi-modal diffusion at scale},
  author={Bao, Fan and Nie, Shen and Xue, Kaiwen and Li, Chongxuan and Pu, Shi and Wang, Yaole and Yue, Gang and Cao, Yue and Su, Hang and Zhu, Jun},
  booktitle={International Conference on Machine Learning},
  pages={1692--1717},
  year={2023}
}

@article{pavlovic2026marigold,
  title={Marigold {V2}: Revisiting Diffusion Transformers for Monocular Depth Estimation},
  author={Pavlovic, Igor and Wandel, Thiemo and Obukhov, Anton and Bartolomei, Luca and Davydov, Andrey and Tosi, Fabio and Poggi, Matteo and S{\"u}sstrunk, Sabine and Dai, Dengxin},
  journal={ACM Transactions on Graphics},
  volume={45},
  number={6},
  pages={204:1--204:14},
  year={2026},
  doi={10.1145/3842528}
}

@article{porcher2026flowwm,
  title={Flow Matching in Feature Space for Stochastic World Modeling},
  author={Porcher, Fran{\c{c}}ois and Carion, Nicolas and Alahari, Karteek and Chen, Shizhe},
  journal={arXiv preprint arXiv:2606.29059},
  year={2026}
}

@inproceedings{li2026back,
  title={Back to basics: Let denoising generative models denoise},
  author={Li, Tianhong and He, Kaiming},
  booktitle={Proceedings of the IEEE/CVF Conference on Computer Vision and Pattern Recognition},
  pages={36115--36125},
  year={2026}
}

@inproceedings{kendall2018multi,
  title={Multi-task learning using uncertainty to weigh losses for scene geometry and semantics},
  author={Kendall, Alex and Gal, Yarin and Cipolla, Roberto},
  booktitle={Proceedings of the IEEE Conference on Computer Vision and Pattern Recognition},
  pages={7482--7491},
  year={2018}
}

@misc{qwen2,
      title={Qwen2 Technical Report}, 
      author={An Yang and Baosong Yang and Binyuan Hui and Bo Zheng and Bowen Yu and Chang Zhou and Chengpeng Li and Chengyuan Li and Dayiheng Liu and Fei Huang and Guanting Dong and Haoran Wei and Huan Lin and Jialong Tang and Jialin Wang and Jian Yang and Jianhong Tu and Jianwei Zhang and Jianxin Ma and Jianxin Yang and Jin Xu and Jingren Zhou and Jinze Bai and Jinzheng He and Junyang Lin and Kai Dang and Keming Lu and Keqin Chen and Kexin Yang and Mei Li and Mingfeng Xue and Na Ni and Pei Zhang and Peng Wang and Ru Peng and Rui Men and Ruize Gao and Runji Lin and Shijie Wang and Shuai Bai and Sinan Tan and Tianhang Zhu and Tianhao Li and Tianyu Liu and Wenbin Ge and Xiaodong Deng and Xiaohuan Zhou and Xingzhang Ren and Xinyu Zhang and Xipin Wei and Xuancheng Ren and Xuejing Liu and Yang Fan and Yang Yao and Yichang Zhang and Yu Wan and Yunfei Chu and Yuqiong Liu and Zeyu Cui and Zhenru Zhang and Zhifang Guo and Zhihao Fan},
      year={2024},
      eprint={2407.10671},
      archivePrefix={arXiv},
      primaryClass={cs.CL},
      url={https://arxiv.org/abs/2407.10671}, 
}

@misc{siglip,
      title={Sigmoid Loss for Language Image Pre-Training}, 
      author={Xiaohua Zhai and Basil Mustafa and Alexander Kolesnikov and Lucas Beyer},
      year={2023},
      eprint={2303.15343},
      archivePrefix={arXiv},
      primaryClass={cs.CV},
      url={https://arxiv.org/abs/2303.15343}, 
}

@misc{flux2024,
  author       = {{Black Forest Labs}},
  title        = {{FLUX}},
  howpublished = {\url{https://github.com/black-forest-labs/flux}},
  year         = {2024}
}

@misc{lora,
      title={LoRA: Low-Rank Adaptation of Large Language Models}, 
      author={Edward J. Hu and Yelong Shen and Phillip Wallis and Zeyuan Allen-Zhu and Yuanzhi Li and Shean Wang and Lu Wang and Weizhu Chen},
      year={2021},
      eprint={2106.09685},
      archivePrefix={arXiv},
      primaryClass={cs.CL},
      url={https://arxiv.org/abs/2106.09685}, 
}

@misc{bananavision,
      title={Image Generators are Generalist Vision Learners}, 
      author={Valentin Gabeur and Shangbang Long and Songyou Peng and Paul Voigtlaender and Shuyang Sun and Yanan Bao and Karen Truong and Zhicheng Wang and Wenlei Zhou and Jonathan T. Barron and Kyle Genova and Nithish Kannen and Sherry Ben and Yandong Li and Mandy Guo and Suhas Yogin and Yiming Gu and Huizhong Chen and Oliver Wang and Saining Xie and Howard Zhou and Kaiming He and Thomas Funkhouser and Jean-Baptiste Alayrac and Radu Soricut},
      year={2026},
      eprint={2604.20329},
      archivePrefix={arXiv},
      primaryClass={cs.CV},
      url={https://arxiv.org/abs/2604.20329}, 
}
}

\clearpage
\setcounter{page}{1}
\maketitlesupplementary

\appendix
\label{sec:appendix}

The supplementary material is organized as follows. The datasets are described in \cref{sec:data_sup}, and an extended discussion of related work is provided in \cref{sec:supp_related}. The hardware used for training is listed in \cref{sec:hardware_sup}. The implementation and training settings of 2Symm2Flow, including the architecture of the segmentation decoders, are detailed in \cref{sec:implementation_2s2f_sup}, and the implementation, fine-tuning, and evaluation of SenseNova-Vision in \cref{sec:implementation_snv_sup}. Strategies from the literature that did not improve 2Symm2Flow are reported in \cref{sec:failed_sup}, and the segmentation and synthesis latency of 2Symm2Flow and SenseNova-Vision is compared in \cref{sec:latency_sup}. The impact of the dequantization amplitude $\beta$ on 2Symm2Flow's synthesis is analyzed in \cref{sec:dequant_sup}, and the impact of the number of NFEs on synthesis and segmentation in \cref{sec:step_gen_sup,sec:step_seg_sup}, respectively. Finally, example outputs that demonstrate the models' sampling diversity are presented in \cref{sec:div_sup}, and an analysis of segmentation uncertainty on 2Symm2Flow is included in \cref{sec:unc_sup}.

\section{Datasets}
\label{sec:data_sup}

We evaluate on CelebAMask-HQ~\cite{lee2020maskgan} and COCO-Stuff~\cite{caesar2018coco}, summarized in \cref{tab:datasets}.

\begin{table}[ht]
    \centering
    \caption{Summary of the benchmark datasets.}
    \label{tab:datasets}
    {\resizebox{\linewidth}{!}{
    \begin{tabular}{lccc}
        \toprule    
        \textbf{Dataset} & \textbf{Train Images} & \textbf{Test Images} & \textbf{Classes} \\
        \midrule
        CelebAMask-HQ & 24,183 & 2,824 & 19 \\
        COCO-Stuff & 118,287 & 5,000 & 171 \\
        \bottomrule
    \end{tabular}}}
\end{table}

CelebAMask-HQ provides high-resolution face images annotated with fine-grained facial parts, while COCO-Stuff covers complex scenes with both thing and stuff classes. COCO-Stuff does not provide RGB masks, so a custom color palette is generated, assigning a unique color to each of the 171 classes. This enables visualization and evaluation of segmentation predictions in a manner consistent with other datasets that provide pre-defined RGB masks. This palette is used by 2Symm2Flow, whereas the colors used by SenseNova-Vision are described in \cref{sec:implementation_snv_sup}.

CelebAMask-HQ was obtained from Hugging Face\footnote{\url{https://huggingface.co/datasets/eurecom-ds/celeba_hq_mask}}, while COCO-Stuff was downloaded from the official dataset repository\footnote{\url{https://github.com/nightrome/cocostuff}}.

\section{Extended Related Work}
\label{sec:supp_related}

\subsection{Semantic Segmentation}

Semantic segmentation aims to assign a semantic label to each pixel in an image.
Conventional approaches rely on discriminative models, combining a strong feature extraction backbone with a task-specific decoder head for mask prediction~\cite{cheng2021per,cheng2022masked,xie2021segformer,ding2023mevis}, with specialized designs for domains such as face parsing~\cite{zheng2022decoupled,narayan2025segface}.
Diffusion models have also been explored for segmentation, either by generating masks through iterative denoising~\cite{amit2021segdiff,gu2024diffusioninst,wang2024explore} or, more commonly, by leveraging pretrained generators as feature extractors within a discriminative framework~\cite{baranchuk2022label,zhao2023unleashing}.
Work on diffusion-based dense prediction has further shown that the multi-step sampling inherited from generation is often unnecessary, and that a single deterministic step can be both faster and more accurate~\cite{garcia2025fine,he2025lotus}.
A key motivation behind SemFlow~\cite{wang2024semflow} is the interpretation that diffusion models struggle to reconcile their stochastic nature with the deterministic requirements of semantic segmentation; SemFlow therefore replaces diffusion with a rectified flow that directly transports images to masks.
In contrast, SymmFlow~\cite{Caetano_2026} embraces the probabilistic nature of segmentation, accounting for inter-observer variability by pairing the mask with its own noise.
2Symm2Flow retains this formulation during training, but argues that such variability arises from uncertainty at object boundaries and in the label hierarchy rather than from progressively corrupting the image, and therefore reads out a segmentation in a single function evaluation.

\subsection{Semantic Image Synthesis}

Semantic image synthesis, the inverse of semantic segmentation, focuses on generating realistic images from semantic layouts~\cite{li2019diverse,liu2019learning,lv2022semantic}.
Existing approaches generally fall into two categories.
(1)~GAN-based models~\cite{zhu2017unpaired,isola2017image,wang2018high,park2019semantic,wang2021image}, which inject the layout into the generator through, \eg, spatially-adaptive normalization~\cite{park2019semantic} or layout-conditioned convolutions~\cite{liu2019learning}, although many of these methods struggle with mode collapse and produce only unimodal outputs.
(2)~Diffusion models, which treat semantic image synthesis as a conditional generation task where semantic masks act as control signals~\cite{wang2022semantic}, and have been made robust to noisy layouts~\cite{ko2024stochastic} and enriched with spatial and categorical priors~\cite{gao2024scp}.
Some methods further integrate additional conditioning into large pretrained text-to-image models to enhance coherence~\cite{zhang2023adding}, while bridge-based models learn a direct transport between the layout and image domains~\cite{li2023bbdm}.
However, these approaches adopt asymmetric architectures with unidirectional generators, which precludes a unified treatment of semantic segmentation and image synthesis within a single model.

\subsection{Representation Alignment}

Representation alignment (REPA) has emerged as a powerful paradigm for accelerating the training of diffusion and flow-matching transformers.
REPA~\cite{yu2025repa} pioneered this direction by aligning the noisy hidden states of a denoising network with clean-image features from a frozen self-supervised encoder (\eg, DINOv2~\cite{oquab2023dinov2}), yielding over $17\times$ faster training on ImageNet generation.
Subsequent work has extended this idea in several directions: REPA-E~\cite{leng2025repa} unlocks end-to-end joint training of the VAE and the diffusion model via the alignment loss, VA-VAE~\cite{yao2025reconstruction} applies vision-foundation-model alignment directly to the VAE latent space, and REG~\cite{wu2025representation} entangles the image latents with a class token from a foundation model during denoising.
Recently, iREPA~\cite{singh2025irepa} showed that spatial structure, rather than global semantic quality, is the key property of the teacher representation that drives generation performance.
A complementary line of work moves generation into the feature space of foundation models itself.
ReDi~\cite{kouzelis2025boosting} jointly generates VAE latents and semantic features within a single diffusion transformer, while RAE~\cite{zheng2025diffusion} and SVG~\cite{shi2025latent} replace the VAE altogether with a frozen representation encoder paired with a trained decoder, yielding latent spaces that are both generative and semantically rich.
These works use semantic representations to improve \emph{generation}.
2Symm2Flow builds on iREPA, but uses alignment to serve \emph{understanding} as well: both image and mask tokens of a unified model are aligned with the image's features, anchoring each mask token to the semantics of the scene it labels.

\subsection{Unified Multimodal Models}

Unified multimodal models (UMMs) aim to perform visual understanding and generation within a single network~\cite{zhang2025unified}.
Early-fusion models tokenize images into discrete codes and train a single transformer with next-token prediction~\cite{team2024chameleon,wang2024emu3}, while hybrid approaches combine autoregressive text modeling with diffusion or masked modeling for images~\cite{zhou2025transfusion,xie2025showo}.
To mitigate the conflict between the representations required by each task, Janus~\cite{wu2025janus,chen2025janus} decouples the visual encoders for understanding and generation, MetaQueries~\cite{pan2025transfer} bridges a frozen multimodal LLM and a diffusion decoder through learnable queries, and BAGEL~\cite{deng2025bagel} scales a mixture-of-transformers architecture on interleaved data.
SenseNova-U1~\cite{diao2026sensenova} instead operates directly on pixels, without a VAE or a separate vision encoder.
In parallel, generalist vision models cast perception itself as image generation: Painter~\cite{wang2023images} represents task outputs as images, OneDiffusion~\cite{le2025one} and DICEPTION~\cite{zhao2025diception} train a single diffusion model on both generation and dense prediction tasks, and SenseNova-Vision~\cite{han2026vision} formulates detection, segmentation, and depth estimation as instruction-driven generation within a UMM.
These models, however, treat each task as a separate conditional generation problem, and do not exploit the fact that a perception task and its generative counterpart are inverse mappings of the same joint distribution.
Closer to our work, UniDiffuser~\cite{bao2023one} fits marginal, conditional, and joint distributions of image--text pairs with one diffusion transformer by perturbing each modality with an independent timestep.
At the pixel level, SemFlow~\cite{wang2024semflow} and SymmFlow~\cite{Caetano_2026} unify semantic segmentation and semantic image synthesis within a single flow model, with SymmFlow further extending to image-level labels~\cite{caetano2025medsymmflow}.
Unlike UniDiffuser, symmetric flows couple both modalities through a single shared time, such that one modality is clean exactly when the other is pure noise.
2Symm2Flow follows this formulation, and scales it to a pretrained text-to-image flow transformer~\cite{esser2024scaling} whose joint attention processes image and mask tokens as a single sequence.

\section{Hardware}
\label{sec:hardware_sup}

Two different systems were used for training the models: (a)~a system containing 8 RTX PRO 6000 GPUs~(768 GB of VRAM), dual AMD EPYC processors~(96 cores, 192 threads), and 1.54 TB of system memory; and (b)~one DGX B200 system~(NVIDIA Corp., CA, USA), containing 8 B200 GPUs~(1.44 TB of VRAM), dual Intel Xeon Platinum 8570 processors~(112 cores, 224 threads), and 2.16 TB of system memory.

\section{Implementation of 2Symm2Flow}
\label{sec:implementation_2s2f_sup}

2Symm2Flow is built on Stable Diffusion~3.5-Medium~\cite{esser2024scaling} and trained in three stages, whose settings are summarized per dataset in~\cref{tab:train_stage1_sup,tab:train_stage2_sup,tab:train_stage3_sup}. The autoencoder of the base model is kept frozen throughout, and all stages use bfloat16 mixed precision, the AdamW optimizer with $(\beta_1,\beta_2)=(0.9,0.999)$ and no weight decay, gradient clipping at 1.0, and a one-cycle learning rate schedule with cosine annealing and 5\% warmup.


\subsection{Stage 1: Joint Generative Training}

\begin{table}[t]
    \centering
    \small
    \setlength{\tabcolsep}{4pt}
    \renewcommand{\arraystretch}{1.1}
    \caption{Training settings of Stage~1 (joint generative training), performed on system~(b).}
    \label{tab:train_stage1_sup}
    \begin{tabular}{@{}l cc@{}}
        \toprule
        \textbf{Hyperparameters} & \textbf{CelebAMask-HQ} & \textbf{COCO-Stuff} \\
        \midrule
        Trainable                 & Transformer & Transformer \\
        Resolution                & 512$\times$512 & 512$\times$512 \\
        Epochs                    & 200 & 300 \\
        Effective batch size      & 64 & 128 \\
        Peak learning rate        & $6\times10^{-4}$ & $8\times10^{-4}$ \\
        Final learning rate       & $3\times10^{-4}$ & $2\times10^{-4}$ \\
        Modality embedding lr     & $6\times10^{-5}$ & $8\times10^{-5}$ \\
        EMA decay                 & 0.999 & 0.999 \\
        Timestep sampling         & Uniform & Uniform \\
        Image loss weight         & 0.5 & 0.5 \\
        Dequantization $\beta$    & 10.0 & 6.0 \\
        REPA teacher              & DINOv2-B & DINOv2-B \\
        REPA block                & 8 & 8 \\
        REPA weight               & 0.1 & 0.1 \\
        GPUs                      & 4 & 8 \\
        \bottomrule
    \end{tabular}
\end{table}

The settings of the first stage, which fine-tunes the flow transformer on the symmetric flow objective, are listed in \cref{tab:train_stage1_sup}. This stage accounts for most of the training compute and is therefore performed on system~(b). The learned modality embeddings use a lower learning rate and a smaller second moment decay ($\beta_2=0.95$) than the rest of the model, and are kept in single precision, since their small updates would otherwise be lost to the rounding of bfloat16. Timesteps are sampled uniformly, as the logit-normal sampling of Stable Diffusion~3 severely degraded performance, as reported in \cref{sec:failed_sup}. Representation alignment follows iREPA~\cite{singh2025irepa}: the hidden states $h^{(8)}$ of transformer block 8, are projected by a convolutional head and aligned with spatially normalized DINOv2-B~\cite{oquab2023dinov2} features of the image, for both the image and the mask tokens. The projection head is discarded after training.

\subsection{Stage 2: Decoder Training}

The segmentation decoder is a convolutional network trained from scratch, which maps the 16-channel mask latent at $1/8$ of the image resolution directly to per-pixel class logits. An input convolution and a set of residual blocks, each composed of group normalization, SiLU activations, and two $3\times3$ convolutions, first process the latent at its native resolution. Three upsampling stages then double the resolution through nearest-neighbor interpolation, followed by a convolution and further residual blocks, while halving the number of channels down to a minimum width. A final normalization, activation, and $3\times3$ convolution produce the class logits. Unlike the VAE decoder, it contains no attention layers, and most of its capacity is concentrated in the low-resolution stages, where it is cheapest. The three sizes evaluated in \cref{sec:ablation_results} are listed in \cref{tab:decoder_sizes_sup}. Even the Large decoder remains smaller than the SD3 VAE decoder, which has approximately 49M parameters.

\begin{table}[ht]
    \centering
    \small
    \setlength{\tabcolsep}{6pt}
    \renewcommand{\arraystretch}{1.1}
    \caption{Segmentation decoder sizes. Widths are the channels of the latent-resolution stage followed by those of the three upsampling stages, and blocks are the residual blocks per stage. Parameters are given for CelebAMask-HQ\,/\,COCO-Stuff, which differ only in the output layer.}
    \label{tab:decoder_sizes_sup}
    \begin{tabular}{@{}l c c c@{}}
        \toprule
        \textbf{Decoder} & \textbf{Widths} & \textbf{Blocks} & \textbf{Parameters} \\
        \midrule
        Small  & 256\,/\,128\,/\,64\,/\,32   & 2 & 3.6M\,/\,3.6M \\
        Medium & 512\,/\,256\,/\,128\,/\,64  & 2 & 14.2M\,/\,14.3M \\
        Large  & 768\,/\,384\,/\,192\,/\,128 & 3 & 46.4M\,/\,46.6M \\
        \bottomrule
    \end{tabular}
\end{table}

\begin{table}[t]
    \centering
    \small
    \setlength{\tabcolsep}{8pt}
    \renewcommand{\arraystretch}{1.1}
    \caption{Training settings of Stage~2 (decoder training), performed on system~(a). The flow transformer is frozen.}
    \label{tab:train_stage2_sup}
    \begin{tabular}{@{}l cc@{}}
        \toprule
        \textbf{Hyperparameters} & \textbf{CelebAMask-HQ} & \textbf{COCO-Stuff} \\
        \midrule
        Trainable                 & Decoder & Decoder \\
        Number of classes         & 19 & 171 \\
        Resolution                & 512$\times$512 & 512$\times$512 \\
        Epochs                    & 30 & 30 \\
        Effective batch size      & 64 & 64 \\
        Learning rate             & $1\times10^{-4}$ & $1\times10^{-4}$ \\
        Latent source             & Mix & Mix \\
        Predicted latent ratio    & 0.5 & 0.5 \\
        Segmentation loss         & CE + Dice & CE + Dice \\
        CE / Dice weights         & 1 / 1 & 1 / 1 \\
        GPUs                      & 4 & 4 \\
        \bottomrule
    \end{tabular}
\end{table}

The settings of the second stage, which trains the segmentation decoder with the transformer frozen, are listed in \cref{tab:train_stage2_sup}. Since only the lightweight decoder is optimized, this stage is considerably cheaper and is performed on system~(a). The decoder is trained with an equal weighting of cross-entropy and Dice losses, the latter mitigating the imbalance between large and small classes. Half of each batch consists of ground-truth mask latents and the other half of clean mask latents predicted by the frozen transformer~(\emph{mix}), which matches the accuracy of training on predicted latents only while requiring a transformer forward pass for only half of the samples, as shown in \cref{sec:ablation_results}.

\subsection{Stage 3: Latent Alignment}

\begin{table}[t]
    \centering
    \small
    \setlength{\tabcolsep}{4pt}
    \renewcommand{\arraystretch}{1.1}
    \caption{Training settings of Stage~3 (latent alignment), performed on system~(b).}
    \label{tab:train_stage3_sup}
    \begin{tabular}{@{}l cc@{}}
        \toprule
        \textbf{Hyperparameters} & \textbf{CelebAMask-HQ} & \textbf{COCO-Stuff} \\
        \midrule
        Trainable                 & Transf.\ + decoder & Transf.\ + decoder \\
        Resolution                & 512$\times$512 & 512$\times$512 \\
        Epochs                    & 50 & 50 \\
        Effective batch size      & 64 & 128 \\
        Peak learning rate        & $1\times10^{-4}$ & $1\times10^{-4}$ \\
        Final learning rate       & $1\times10^{-5}$ & $1\times10^{-5}$ \\
        Modality embedding lr     & $1\times10^{-5}$ & $1\times10^{-5}$ \\
        EMA decay                 & None & None \\
        Timestep sampling         & Uniform & Uniform \\
        Image loss weight         & 0.5 & 0.5 \\
        Dequantization $\beta$    & 10.0 & 6.0 \\
        REPA teacher              & DINOv2-B & DINOv2-B \\
        REPA block index          & 8 & 8 \\
        REPA weight               & 0.1 & 0.1 \\
        Decoder learning rate     & $5\times10^{-5}$ & $5\times10^{-5}$ \\
        Segmentation loss         & CE + Dice & CE + Dice \\
        Segmentation weight       & 0.1 & 0.1 \\
        GPUs                      & 8 & 8 \\
        \bottomrule
    \end{tabular}
\end{table}

The settings of the third stage, which fine-tunes the transformer and the decoder jointly, are listed in \cref{tab:train_stage3_sup}. This again requires backpropagating through the full transformer and is performed on system~(b). The segmentation loss is computed on the clean mask latent predicted by the transformer within the same forward pass used for the flow objective, so that no additional transformer evaluation is required. The flow objective is retained to keep the predicted mask latents close to the latent space of the autoencoder, preserving synthesis quality. The decoder uses its own learning rate and gradient clipping, so that its gradients neither dominate nor are dominated by those of the transformer.

\providecommand{\snvtodo}[1]{\textcolor{red}{\textbf{[TODO: #1]}}}
\providecommand{\snvfigdir}{figures/sensenova}

\section{Implementation of SenseNova-Vision}
\label{sec:implementation_snv_sup}

\subsection{Model}
SenseNova-Vision~\cite{han2026vision} builds on BAGEL-7B-MoT~\cite{deng2025bagel}, a mixture of two Qwen2-7B experts~\cite{qwen2} with shared self-attention (about 14B parameters, 7B active per token): an understanding expert for text and SigLIP~\cite{siglip} ViT tokens, and a generation expert for FLUX.1 VAE~\cite{flux2024} tokens, one per 16$\times$16 pixels. Text is generated autoregressively, and images by rectified flow on the VAE latents, conditioned on a causal prefix of text and clean image tokens. Dense perception is cast as image generation: a segmentation is a color-coded map generated from the photo and a prompt.

\subsection{Application to Both Tasks}
Segmentation is posed in two formats. In the \emph{palette} format, the prompt lists a fixed color for every class, using the official palette for CelebAMask-HQ and, for COCO-Stuff, which has none, a palette generated by farthest-point sampling in RGB; the generated map is decoded by snapping each pixel to the nearest palette color. In the \emph{legend} format, the released model's own, the prompt lists the class names; the model first writes a legend \texttt{<p>name<color>(R, G, B)</color></p>} of the classes present, ordered by area, and then generates the map in those colors, which is decoded through the legend. Synthesis conditions on the map in the fixed palette, with a prompt that lists the colors of the classes present. Zero-shot, segmentation is additionally evaluated with one binary mask per class, and synthesis uses a prompt with region names. The zero-shot results in \cref{tab:sys_results} use the legend format, the native format of the released model.

\subsection{Training}
Each model is trained on one dataset, from the released weights, on an equal mix of one segmentation format and synthesis, at 512$\times$512 (CelebAMask-HQ) or a longer side of 512 pixels (COCO-Stuff). The training objective is the flow-matching loss on the generated latents plus, in the legend format, a cross-entropy on the legend tokens (weight 0.25 for LoRA, 1.0 for full fine-tuning). LoRA~\cite{lora} adapters of rank 16 on all linear layers of both experts (80.7M parameters) are trained on a single B200 GPU for 4,000 updates of 131k tokens (about 150k samples), with a learning rate of $2\times10^{-4}$ and cosine decay. Full fine-tuning trains all weights except the VAE on 8 B200 GPUs with 131k tokens per GPU, a learning rate of $3.5\times10^{-5}$ (cosine decay to $3.5\times10^{-7}$) and EMA weights for 2000 update steps.

\begin{table}[t]
  \centering
  \caption{Training settings of the SenseNova-Vision full fine-tunes in the legend format, performed on system (b). Both runs start from the released weights and are evaluated with the EMA weights of the selected update.}
  \label{tab:snv_train}
  \footnotesize
  \begin{tabular}{@{}lcc@{}}
    \toprule
    \textbf{Hyperparameters}                  & \textbf{CelebAMask-HQ}          & \textbf{COCO-Stuff}            \\
    \midrule
    Trainable                        & All but VAE            & All but VAE            \\
    Initialization                   & Released (EMA)         & Released (EMA)         \\
    Task mix (seg.\ / syn.)          & 0.5 / 0.5              & 0.5 / 0.5              \\
    Resolution                       & 512$\times$512         & long side 512          \\
    Scheduled updates                  & 2,000                  & 2,000                  \\
    Tokens per GPU                   & 131k                   & 131k                   \\
    Samples per update               & 298                    & 346                    \\
    Optimizer                        & AdamW                  & AdamW                  \\
    $(\beta_1, \beta_2)$, $\epsilon$ & (0.9, 0.95), $10^{-15}$ & (0.9, 0.95), $10^{-15}$ \\
    Weight decay                     & 0                      & 0                      \\
    Peak learning rate               & $3.5 \times 10^{-5}$   & $3.5 \times 10^{-5}$   \\
    Final learning rate              & $3.5 \times 10^{-7}$   & $3.5 \times 10^{-7}$   \\
    Schedule                         & Cosine                 & Cosine                 \\
    Warmup updates                   & 100                    & 100                    \\
    Gradient clipping                & 1.0                    & 1.0                    \\
    EMA decay                        & 0.995                  & 0.995                  \\
    Timestep sampling                & Logit-normal, shift 4  & Logit-normal, shift 4  \\
    Flow loss weight                 & 1.0                    & 1.0                    \\
    Legend CE weight                 & 1.0                    & 1.0                    \\
    Cond.\ dropout (text/ViT/VAE) & 0.05 / 0.1 / 0.1       & 0.05 / 0.1 / 0.1       \\
    Precision                        & bfloat16               & bfloat16               \\
    GPUs                             & 8                      & 8                      \\
    \bottomrule
  \end{tabular}
\end{table}

\subsection{Evaluation}\label{sec:eval_snv_sup}
We use the released inference settings: 50 sampling steps with text guidance 4, and image guidance 1.0 for synthesis, ablated from $\{1.0, 1.2, 1.5, 2.0\}$. Segmentation is scored with the protocol of \cref{tab:sys_results}: on COCO-Stuff, pixels predicted as unlabeled (black) take the nearest predicted class instead of counting as abstentions, and on CelebAMask-HQ, ground-truth background is ignored. In the palette format, the soft edge between two regions can pass through the color of a third class and become a thin false band after snapping (\eg, the lower lip lies between background and hair in the CelebAMask-HQ palette). We therefore post-process the predictions of all models: pixels that no 3$\times$3 square of their class covers are refilled with the nearest remaining class. This raises the fine-tuned palette-format models by 3--7 mIoU and the fine-tuned legend-format models by 0.5--2.7. FID is computed on 50k samples against the training photos.

\begin{table}[t]
  \centering
  \caption{SenseNova-Vision on CelebAMask-HQ and COCO-Stuff: segmentation mIoU on the validation splits (\%, protocol of \cref{tab:sys_results}) without (w/o) and with (w/) the thin-region post-processing of \cref{sec:eval_snv_sup}, and FID-50k.
  On COCO-Stuff, pixels predicted as unlabeled take the nearest predicted class in both mIoU columns.
  The zero-shot rows differ only in the segmentation format and share one synthesis run.
  All models use 50 sampling steps (2$\times$50 NFEs) unless stated.}
  \label{tab:snv}
  \setlength{\tabcolsep}{3pt}
  \begin{tabular}{@{}lcccccc@{}}
    \toprule
                       & \multicolumn{4}{c}{\textbf{mIoU $\uparrow$}}                               & \multicolumn{2}{c}{\textbf{FID $\downarrow$}} \\
    \cmidrule(lr){2-5} \cmidrule(l){6-7}
                       & \multicolumn{2}{c}{\textbf{CelebA}}      & \multicolumn{2}{c}{\textbf{COCO}}        &               &               \\
    \cmidrule(lr){2-3} \cmidrule(lr){4-5}
    \textbf{Configuration}      & \textbf{w/o }          & \textbf{w/}            & \textbf{w/o}           & \textbf{w/}            & \textbf{CelebA}        & \textbf{COCO}          \\
    \midrule
    Zero-shot, palette & 30.8          & 32.3          & 3.0           & 3.1           & 71.8          & 79.1          \\
    Zero-shot, legend  & 14.4          & 14.5          & 35.8          & 36.2          & 71.8          & 79.1          \\
    Zero-shot, binary  & 49.3          & 49.1          & --            & --            & 71.8          & 79.1          \\
    \midrule
    LoRA, palette      & 70.4          & 76.4          & 41.6          & 44.7          & 9.7           & 7.4           \\
    \quad 1 step       & 61.2          & 67.8          & --            & --            & --            & --            \\
    Full, palette      & 71.0          & 77.1          & 38.9          & 42.3          & 7.9           & \textbf{4.9}  \\
    LoRA, legend       & 75.0          & 77.6          & 47.5          & 48.0          & 11.7          & 6.9           \\
    Full, legend       & \textbf{75.9} & \textbf{78.6} & \textbf{48.7} & \textbf{49.2} & \textbf{6.6}  & 5.3           \\
    \bottomrule
  \end{tabular}
\end{table}

\begin{figure*}[t]
  \centering
  \includegraphics[width=\textwidth]{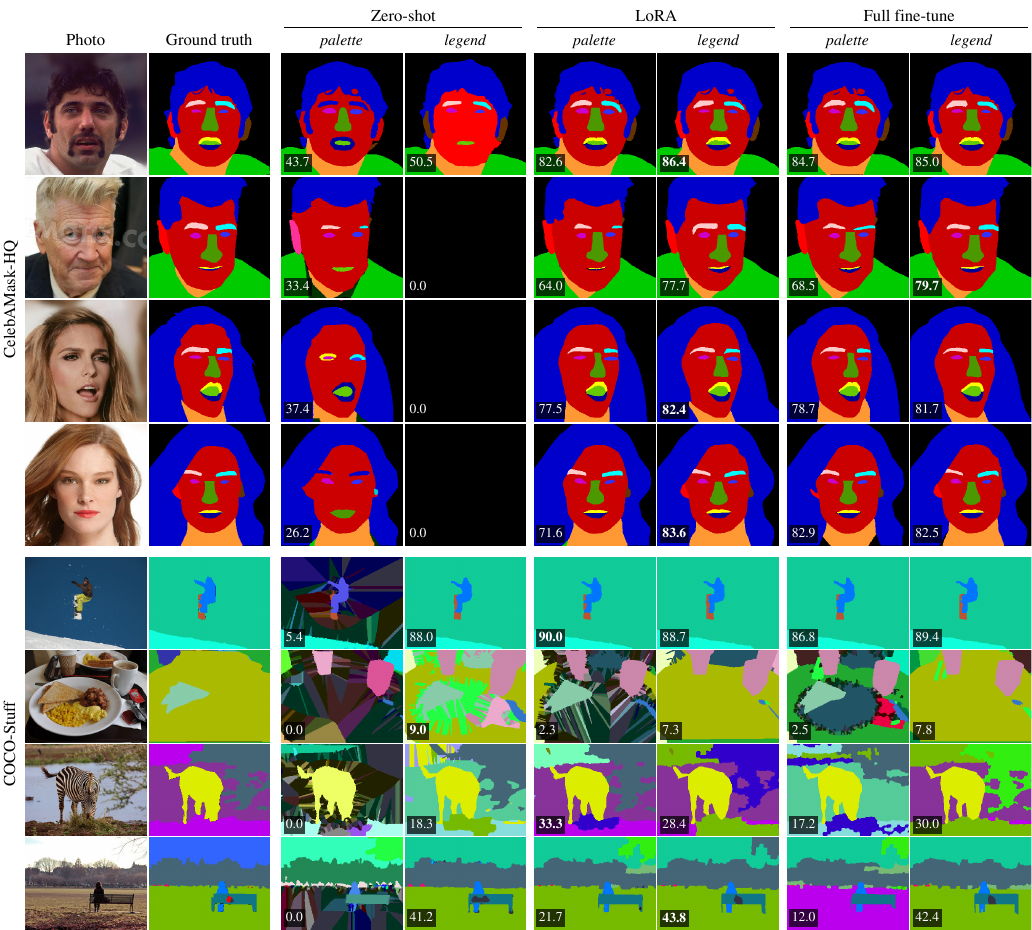}
  \caption{SenseNova-Vision segmentation on four random validation images per dataset (top: CelebAMask-HQ; bottom: COCO-Stuff, drawn among landscape images and center-cropped to 4:3). Zero-shot, LoRA and full fine-tuning, each with the palette and the legend format, as in \cref{tab:snv}. Maps are shown as scored: on COCO-Stuff, pixels predicted as no class take the nearest predicted class, then thin regions are removed on both datasets. Numbers are the per-image mIoU (\%) under the protocol of \cref{tab:snv}, averaged over the classes present in the image's ground truth or prediction; bold marks the best in each row. An all-black zero-shot legend map predicts only background, as for 34\% of the CelebAMask-HQ validation images.}
  \label{fig:snv_seg}
\end{figure*}

\begin{figure*}[t]
  \centering
  \includegraphics[width=\textwidth]{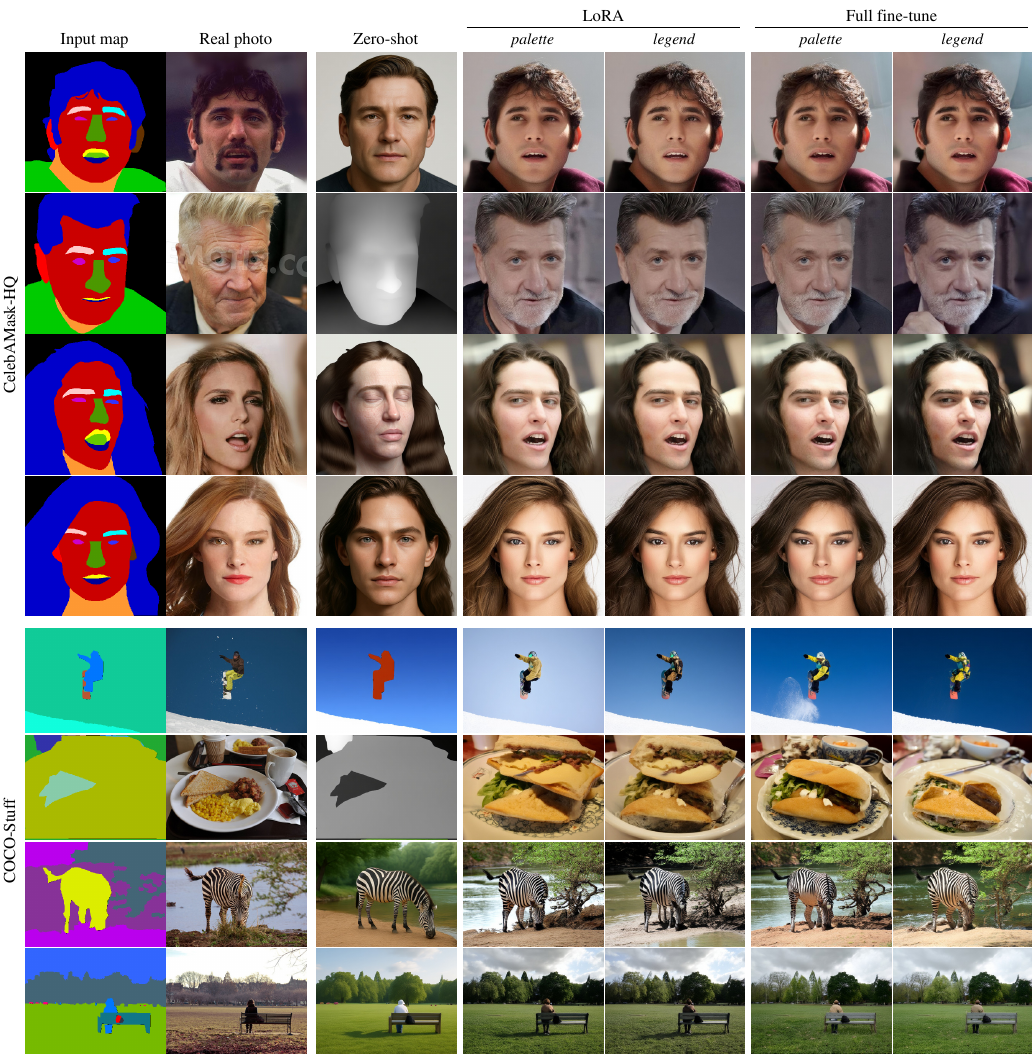}
  \caption{SenseNova-Vision image synthesis from the validation maps of \cref{fig:snv_seg} (top: CelebAMask-HQ; bottom: COCO-Stuff, center-cropped to 4:3). Every model receives the same map in the official palette and starts from the same noise; palette and legend name the segmentation format the model was trained with. Each image is the first sample of that model's FID-50k set in \cref{tab:snv}, without selection.}
  \label{fig:snv_syn}
\end{figure*}

\subsection{Main Ablations}
The results are summarized in \cref{tab:snv}. \emph{Fine-tuning is required in both directions:} zero-shot, the model often returns depth maps instead of photographs, and its legends miss many COCO-Stuff classes. \emph{The output format matters most:} with the same budget, the legend format improves the LoRA by 1.2~mIoU on CelebAMask-HQ and 3.3 on COCO-Stuff. On COCO-Stuff, the gain comes from the class names; the remaining errors are dominated by the legend, since classes missing from it cover 19.5\% of the labeled pixels, mostly siblings in the label hierarchy (\emph{fog} called \emph{sky}, \emph{clothes} absorbed by \emph{person}). On CelebAMask-HQ, most of the gain comes from decoding: palette colors that lie between those of neighboring classes (\eg, the lower lip between background and hair) leave thin false bands at region boundaries. Removing pixels that no 3$\times$3 square of their class covers brings the full palette fine-tune to 77.1, within 0.5 of the legend LoRA (77.6). \emph{Full fine-tuning} lowers the FID over LoRA in every setting. In the legend format, it also improves segmentation, giving the best model on both datasets (+1.0~mIoU on CelebAMask-HQ and +1.2 on COCO-Stuff over the legend LoRA, the latter with a 95\% bootstrap interval of [0.5, 1.8]), whereas in the palette format it lowers the COCO-Stuff mIoU from 44.7 to 42.3. The full palette fine-tune reaches 4.9 on COCO-Stuff, slightly below the 5.3 of the full legend fine-tune, but at a cost of 6.9~mIoU in segmentation. \emph{Multi-step integration is necessary:} a single Euler step costs 8.6 mIoU on CelebAMask-HQ. With 50 steps, SenseNova-Vision takes 10.0\,s (COCO-Stuff) and 13.8\,s (CelebAMask-HQ) per segmentation, including the legend, and 4.9\,s and 5.4\,s per synthesis on a single B200 GPU.

\section{Failed Experiments}
\label{sec:failed_sup}

This section lists strategies from the literature that were evaluated during the development of 2Symm2Flow but did not improve its performance. They are reported to inform future work on symmetric and bidirectional flows.

\paragraph{$x$-prediction.}
Recent work advocates predicting the clean sample instead of the velocity~\cite{li2026back}. In the symmetric formulation, the velocity of each modality must then be recovered from its predicted clean sample by dividing by the remaining time to its clean endpoint, \ie, $t$ for the image and $1-t$ for the mask, where the image is clean at $t=0$ and the mask at $t=1$. Since the two modalities reach their clean endpoints at opposite ends of the trajectory, this conversion becomes ill-conditioned near the endpoints, and training proved unstable in one of the two directions.

\paragraph{Normally distributed dequantization.}
Color-coded masks are dequantized by adding uniform noise scaled by $\beta$, as analyzed in \cref{sec:dequant_sup}. Replacing it with zero-mean Gaussian noise, clipped to the same range, which concentrates the perturbations around the original colors, brought no gains.

\paragraph{Uncertainty-based loss weighting.}
The image and mask velocity losses are combined with fixed weights. Learning these weights through homoscedastic uncertainty~\cite{kendall2018multi}, so as to automatically balance both terms, brought no gains.

\paragraph{Modality-specific projection layers.}
Instead of sharing all layers between image and mask tokens, the mask tokens were given their own input patch projection, output projection, and final adaptive layer normalization, each initialized from its pretrained counterpart. This brought no gains over shared layers, suggesting that the learned modality embeddings already suffice to distinguish both modalities.

\paragraph{Logit-normal timestep sampling.}
Stable Diffusion~3 samples timesteps from a logit-normal distribution, which concentrates training on intermediate timesteps~\cite{esser2024scaling}. In 2Symm2Flow, this caused a drastic drop in performance. We hypothesize that this stems from the bidirectional nature of the process: each endpoint of the trajectory is the starting point of one of the two tasks, $t=0$ for segmentation, which is performed in a single NFE, and $t=1$ for synthesis. Undersampling the endpoints thus deprives the model of training signal precisely where both tasks begin. Timesteps are therefore sampled uniformly.

\section{Latency}
\label{sec:latency_sup}

For the latency study, we focus on the two best-performing UMMs: 2Symm2Flow and SenseNova-Vision. Both methods are timed under the same protocol on a single B200 GPU from system (b), with batch size 1, a resolution of $512\times512$ and \texttt{bfloat16} mixed precision. We time the full inference path from model input to final output, which consists of three stages: (i)~encoding the input, either the RGB image for segmentation or the semantic mask for generation; (ii)~the forward passes of the main network; and (iii)~decoding the network output into a per-pixel class map for segmentation or an RGB image for generation. For our method, segmentation uses 1 NFE followed by a latent segmentation decoder, which we evaluate in three variants, and generation uses 25 NFEs followed by the VAE decoder. For SenseNova-Vision we use 50 sampling steps (2$\times$50 NFEs) for segmentation and generation, following its default inference settings, and segmentation includes generating the legend. Since its cost depends on the number of tokens and, for segmentation, on the length of the legend, it is reported separately for each dataset. Each configuration first runs 10 untimed warm-up passes, which absorb one-off costs such as kernel selection and memory allocation. It is then timed over 100 runs, with the GPU synchronized before and after each run so that every measurement captures the full wall-clock time. We report the average latency across runs.

\begin{table}[ht]
    \centering
    \setlength{\tabcolsep}{10pt}
    \renewcommand{\arraystretch}{1.1}
    \caption{Latency of the selected models on segmentation and generation tasks.}
    \label{tab:latency_sup}
    \resizebox{\columnwidth}{!}{
    \begin{tabular}{@{}l cc@{}}
        \toprule
         & \multicolumn{2}{c}{\textbf{Latency~(ms)}} \\
         \cline{2-3}
         \textbf{Model} & \textbf{Generation} & \textbf{Segmentation} \\
        \midrule
        2Symm2Flow-S & 755 & 41 \\
        2Symm2Flow-M & 755 & 45 \\
        2Symm2Flow-L & 755 & 55 \\
        SenseNova-Vision (CelebA) & 5,400 & 13,800 \\
        SenseNova-Vision (COCO) & 4,900 & 10,000 \\
        \bottomrule
    \end{tabular}}
\end{table}

As reported in \cref{tab:latency_sup}, 2Symm2Flow achieves latencies that are two orders of magnitude lower than SenseNova-Vision for semantic segmentation and 6--7$\times$ lower for image generation.

\section{Dequantization Impact on Generation}
\label{sec:dequant_sup}

The FID-10K obtained with different amplitudes of the dequantization noise $\beta$ added to the color-coded masks during training is reported in \cref{tab:dequant_sup}. The CelebAMask-HQ results were computed using the 2Symm2Flow-S variant, while the COCO-Stuff results were computed on the 2Symm2Flow-M variant. As anticipated, the models achieve stronger results when used within the same $\beta$ range specified during training, namely 10.0 for CelebAMask-HQ and 6.0 for COCO-Stuff. As this parameter deviates further from its training value, the generation quality correspondingly degrades.

\begin{table}[ht]
    \centering
    \setlength{\tabcolsep}{8pt}
    \renewcommand{\arraystretch}{1.1}
    \caption{Impact of the dequantization amplitude $\beta$ on semantic image synthesis~(FID-10K\,$\downarrow$).}
    \label{tab:dequant_sup}
    \resizebox{\columnwidth}{!}{
    \begin{tabular}{@{}l ccccc@{}}
        \toprule
         & \multicolumn{5}{c}{\textbf{$\beta$}} \\
         \cline{2-6}
         \textbf{Dataset} & \textbf{4.0} & \textbf{6.0} & \textbf{8.0} & \textbf{10.0} & \textbf{12.0} \\
        \midrule
        CelebAMask-HQ & 10.6 & 7.3 & 6.2 & \textbf{5.9} & \textbf{5.9} \\
        COCO-Stuff    & 8.5 & \textbf{8.3} & 8.5 & 8.8 & 9.1 \\
        \bottomrule
    \end{tabular}}
\end{table}

\section{Inference Steps on Generation}
\label{sec:step_gen_sup}

\begin{figure*}[ht]
    \centering
    \includegraphics[width=\textwidth]{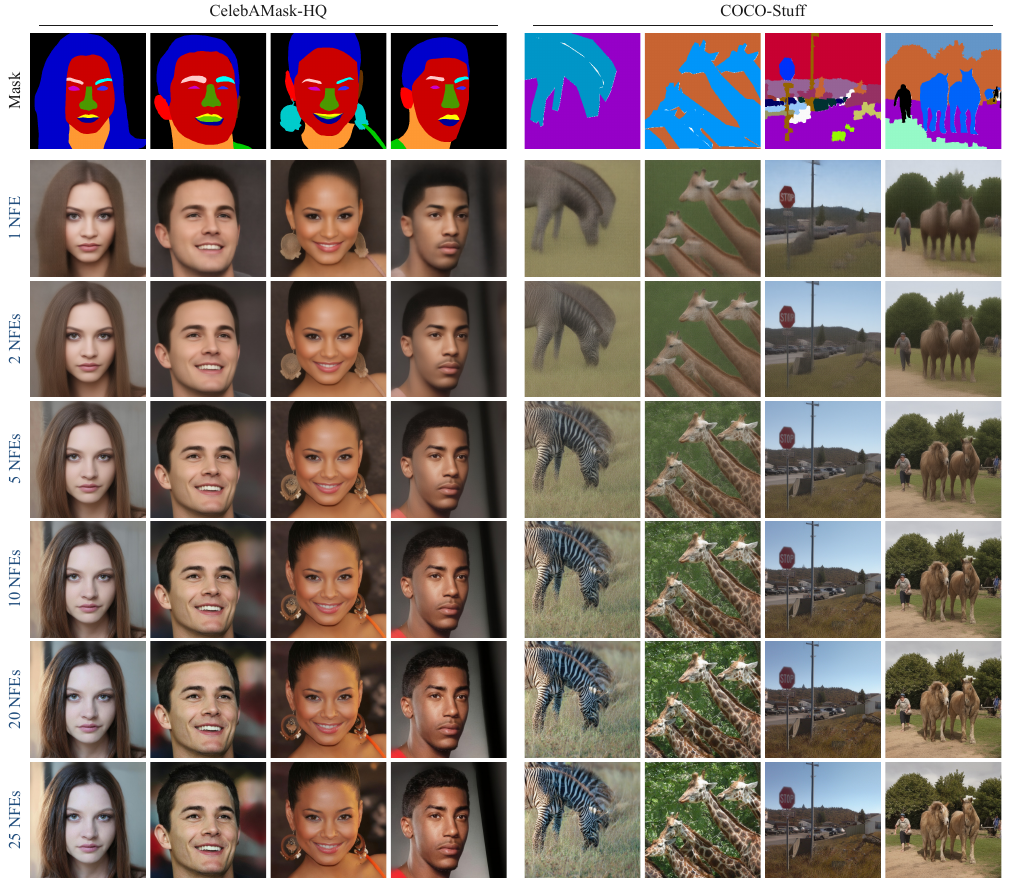}
    \caption{Samples of the 2Symm2Flow models trained on CelebAMask-HQ and COCO-Stuff using different sampling steps.}
    \label{fig:steps_gen_symm_supp}
\end{figure*}

\begin{figure*}[ht]
    \centering
    \includegraphics[width=\textwidth]{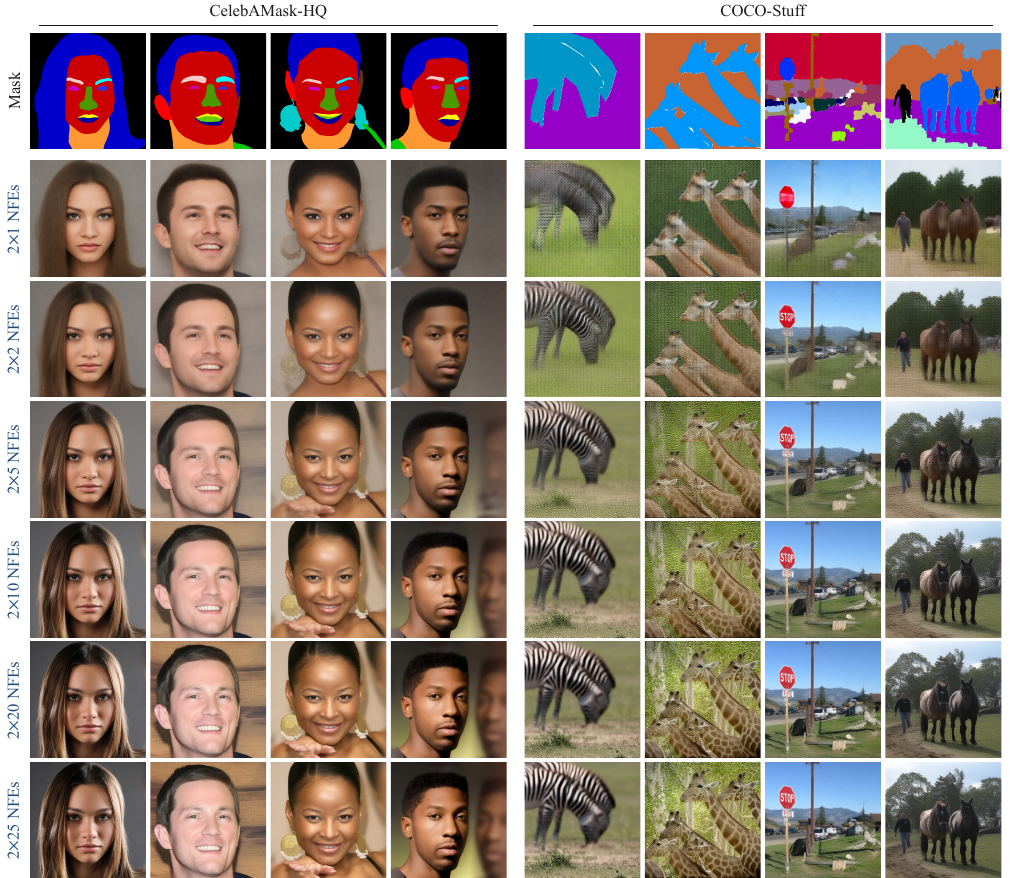}
    \caption{Samples of the SenseNova-Vision + Ours (FT) models trained on CelebAMask-HQ and COCO-Stuff using different sampling steps. FT denotes full fine-tuning, reported as \emph{Full} in the tables.}
    \label{fig:steps_gen_sense_supp}
\end{figure*}

The FID-10K of 2Symm2Flow for an increasing number of NFEs is reported in \cref{tab:steps_gen_sup}. SenseNova-Vision is not evaluated quantitatively in this setting, as sampling is too costly. Consistent with typical behavior in generative modeling, using more NFEs reduces the FID. This is consistent with the qualitative results in \cref{fig:steps_gen_symm_supp} and also \cref{fig:steps_gen_sense_supp}, which display samples produced from the same masks and initial noise while increasing the NFEs from 1 to 25. In this respect, the two models behave quite similarly. After just one NFE, the overall scene composition is largely fixed: on CelebAMask-HQ, the pose, facial features, and accessories like earrings are stable, and on COCO-Stuff, the location and outline of each object remain consistent across all compute budgets. With only 1 or 2 NFEs, though, the generations of SenseNova-Vision show grid-pattern artifacts, while those of 2Symm2Flow look soft and lack high-frequency details, such as skin texture or zebra stripes. These details only emerge from 5~NFEs onwards. Beyond 10~NFEs, additional steps mostly refine fine details, contrast, and background elements, with little change to the overall composition. This indicates that, unlike segmentation, synthesis benefits from multi-step integration, motivating the number used in the baseline comparison.

\begin{table}[t]
    \centering
    \setlength{\tabcolsep}{6pt}
    \renewcommand{\arraystretch}{1.1}
    \caption{Impact of the number of NFEs on semantic image synthesis~(FID-10K\,$\downarrow$).}
    \label{tab:steps_gen_sup}
    \resizebox{\columnwidth}{!}{
    \begin{tabular}{@{}l cccccc@{}}
        \toprule
         & \multicolumn{6}{c}{\textbf{NFEs}} \\
         \cline{2-7}
         \textbf{Dataset} & \textbf{1} & \textbf{2} & \textbf{5} & \textbf{10} & \textbf{20} & \textbf{25} \\
        \midrule
        CelebAMask-HQ & 90.7  & 67.3 & 31.7 & 13.0 & 6.7 & \textbf{5.9} \\
        COCO-Stuff    & 108.9 & 67.9 & 22.0 & 11.8 & 8.7 & \textbf{8.3} \\
        \bottomrule
    \end{tabular}}
\end{table}

\begin{table}[t]
    \centering
    \setlength{\tabcolsep}{6pt}
    \renewcommand{\arraystretch}{1.1}
    \caption{Impact of the number of NFEs on semantic segmentation~(mIoU\,$\uparrow$). SD3-VAE denotes the Stage~1 model with masks decoded by the SD3 VAE, and E2E the Small, Medium, and Large segmentation decoders after end-to-end latent alignment.}
    \label{tab:steps_seg_sup}
    \resizebox{\columnwidth}{!}{
    \begin{tabular}{@{}l cccccc@{}}
        \toprule
         & \multicolumn{6}{c}{\textbf{NFEs}} \\
         \cline{2-7}
         \textbf{Decoder} & \textbf{1} & \textbf{2} & \textbf{5} & \textbf{10} & \textbf{20} & \textbf{25} \\
        \midrule
        \multicolumn{7}{@{}l}{\textit{CelebAMask-HQ}} \\
        \addlinespace[2pt]
        SD3-VAE & 68.1 & 71.2 & \textbf{72.0} & 71.7 & 71.4 & 71.3 \\
        Small-E2E   & \textbf{80.5} & 78.7 & 78.1 & 77.7 & 77.1 & 77.1 \\
        Medium-E2E  & \textbf{80.4} & 79.2 & 78.4 & 77.6 & 77.3 & 77.5 \\
        Large-E2E   & \textbf{80.5} & 79.0 & 78.5 & 78.1 & 77.7 & 77.3 \\
        \addlinespace[4pt]
        \multicolumn{7}{@{}l}{\textit{COCO-Stuff}} \\
        \addlinespace[2pt]
        SD3-VAE & 25.8 & 28.1 & 32.7 & 34.6 & 36.3 & \textbf{36.8} \\
        Small-E2E   & \textbf{43.7} & 36.2 & 37.4 & 38.8 & 39.8 & 39.9 \\
        Medium-E2E  & \textbf{46.2} & 37.0 & 37.4 & 38.5 & 39.5 & 39.7 \\
        Large-E2E   & \textbf{45.8} & 36.9 & 36.9 & 38.4 & 39.2 & 39.3 \\
        \bottomrule
    \end{tabular}}
\end{table}

\section{Inference Steps on Segmentation}
\label{sec:step_seg_sup}

This section evaluates whether multi-step integration benefits segmentation once masks are decoded with the segmentation decoder. The mIoU obtained with an increasing number of NFEs on both datasets is reported in \cref{tab:steps_seg_sup}. Models trained only in Stage~1, \ie, those that use the SD3-VAE decoder, show improved segmentation as the number of NFEs increases. However, for CelebAMask-HQ, this only happens up to a limit; beyond that, error accumulation degrades segmentation quality. In contrast, the aligned models achieve substantially better performance with a single NFE, and their accuracy decreases with additional NFEs, consistent with the decoder and the latent alignment being optimized for the one-step prediction.

\section{Sampling Diversity}
\label{sec:div_sup}

\begin{figure*}[ht]
    \centering
    \includegraphics[width=\textwidth]{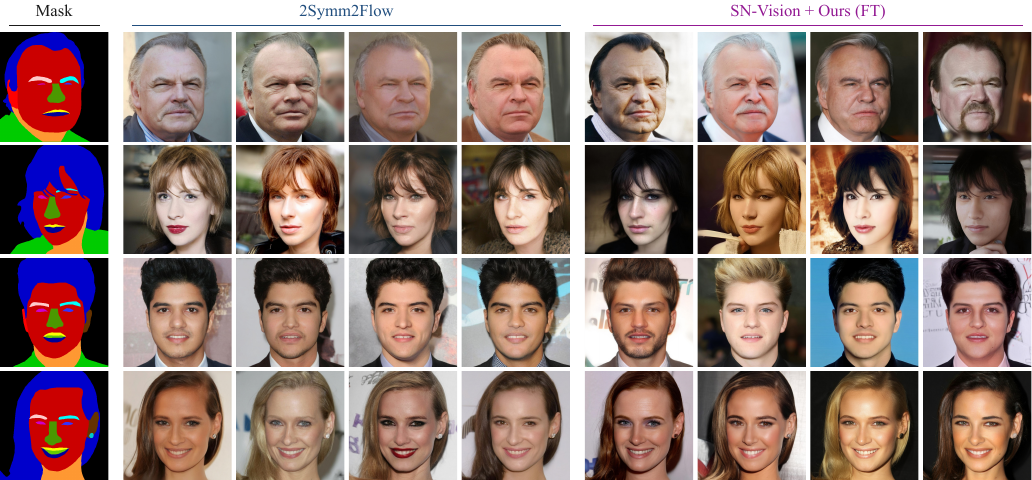}
    \caption{Samples of the 2Symm2Flow-S and SenseNova-Vision + Ours (FT) models trained on CelebAMask-HQ using the same conditioning mask.}
    \label{fig:div_gen_celeb_supp}
\end{figure*}

\begin{figure*}[ht]
    \centering
    \includegraphics[width=\textwidth]{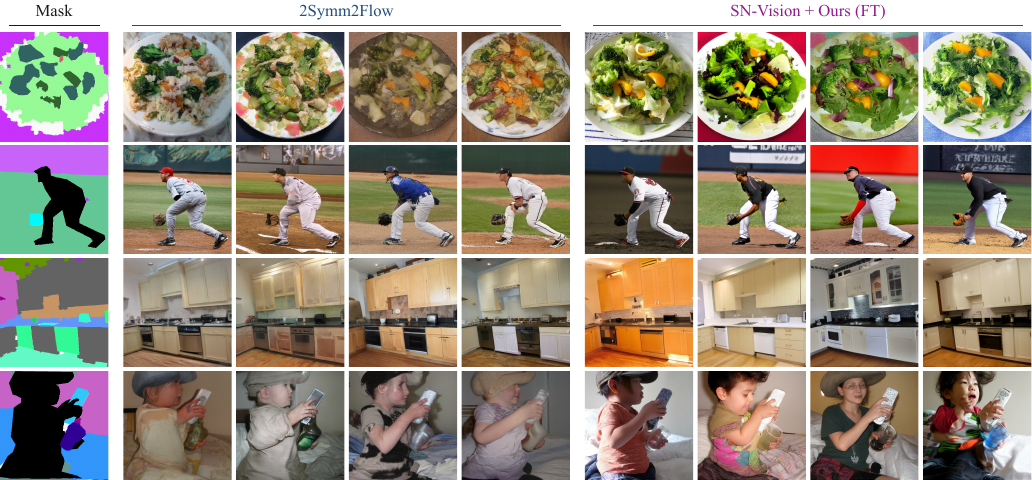}
    \caption{Samples of the 2Symm2Flow-M and SenseNova-Vision + Ours (FT) models trained on COCO-Stuff using the same conditioning masks.}
    \label{fig:div_gen_coco_supp}
\end{figure*}

Four examples per model, all produced using the same conditioning mask but different initial noise seeds, are presented in \cref{fig:div_gen_celeb_supp,fig:div_gen_coco_supp}. The SenseNova-Vision samples were produced using 2$\times$50 NFEs, whereas the 2Symm2Flow samples were generated with 25 NFEs. All samples respect the layout imposed by the mask while varying substantially in every attribute that the mask leaves unspecified. On CelebAMask-HQ, the samples differ in identity, hair color, skin tone, makeup, lighting, and background while preserving the pose, facial geometry, and expression dictated by the mask. On COCO-Stuff, both models vary the appearance of each region within its semantic class, such as the ingredients of the dish and the pattern of the plate, the uniform of the baseball player, or the materials and colors of the kitchen cabinets. For 2Symm2Flow, this confirms that pairing each modality with its own noise preserves the diversity required by the one-to-many nature of semantic image synthesis.

\section{Segmentation Uncertainty}
\label{sec:unc_sup}

Besides the class map, 2Symm2Flow provides a per-pixel estimate of how confident each prediction is, at no extra cost. For every pixel $i$, the segmentation decoder outputs one logit per class, and a softmax turns these into a distribution $p_i(c)$ over the $C$ classes, whose argmax is the predicted class. We take the normalized entropy of this distribution as the \emph{class uncertainty} of pixel $i$ 
\begin{equation}
  u_i = -\frac{1}{\log C} \sum_{c=1}^{C} p_i(c) \log p_i(c) \in [0, 1].
  \label{eq:class_uncertainty}
\end{equation}
It is $0$ when all probability mass lies on a single class and $1$ when the mass is spread uniformly over all classes. Since $p_i$ is the same distribution that yields the segmentation, $u_i$ comes from the same single function evaluation and needs no additional sampling or forward passes. To assess whether it is informative, we compare it with the \emph{segmentation error}, \ie the pixels whose predicted class differs from the ground truth, ignoring unlabeled pixels as in the evaluation.

\begin{figure*}[t]
  \centering
  \includegraphics[width=\linewidth]{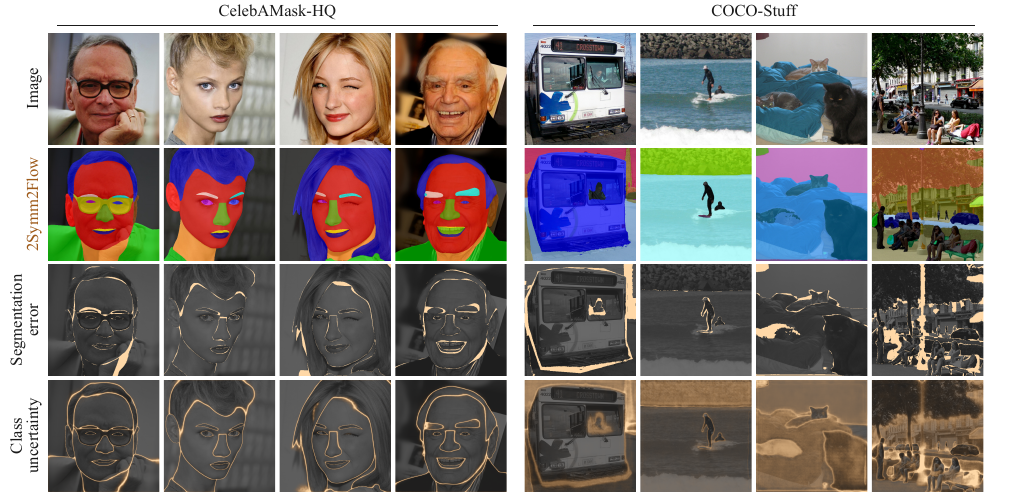}
  \caption{Class uncertainty of 2Symm2Flow on CelebAMask-HQ and COCO-Stuff. The rows show the input image, 2Symm2Flow segmentation, segmentation error, and class uncertainty. Errors and uncertainty are shown in orange over the darkened image; the uncertainty is scaled for visibility.}
  \label{fig:seg_uncertainty}
\end{figure*}

Both maps are shown in \cref{fig:seg_uncertainty} for four validation images per dataset, segmented in a single step. The uncertainty concentrates where the errors occur, namely at object boundaries and in partly occluded or ambiguous regions.

\end{document}